\documentclass[10pt,twocolumn,letterpaper]{article}

\usepackage{cvpr}              

\usepackage{cuted} 

\usepackage{currfile} 

\usepackage{caption} 

\usepackage{multirow}
\usepackage{colortbl}
\definecolor{tablegray}{gray}{0.92}
\usepackage{tabularx}

\definecolor{cvprblue}{rgb}{0.21,0.49,0.74}
\usepackage[pagebackref,breaklinks,colorlinks,allcolors=cvprblue]{hyperref}

\def\confName{CVPR}
\def\confYear{2027}

\title{Omni Referring Expression Segmentation for Earth Observation}

\author{
\textbf{Junjie Zhou}$^{1,*}$,
\textbf{Liang Yao}$^{1,*}$,
\textbf{Chuanyi Zhang}$^{1}$,
\textbf{Haoyuan Wang}$^{1}$\\
\textbf{Qian Li}$^{1}$,
\textbf{Wenxiao Zhang}$^{1}$,
\textbf{Fan Liu}$^{1,2,\dagger}$\\[3pt]
$^{1}$Hohai University\\
$^{2}$Key Laboratory of Water Big Data Technology
of Ministry of Water Resources\\[3pt]
{\small $^{*}$Equal contribution.
\quad $^{\dagger}$Corresponding author.}\\
{\tt\small Email: fanliu@hhu.edu.cn}\\[3pt]
}

\begin{document}
\maketitle
\begin{abstract}
Referring expression segmentation has shown promise as a unified interface for diverse Earth observation tasks. Yet this unification has primarily expanded task coverage, while target specification remains predominantly text-based. 
This leaves a gap between model capability and natural user interaction. Users may specify a target through text, speech, or a visual example, alone or in combination. 
To accommodate diverse forms of user input, we study omni referring expression segmentation, where a single model supports text, speech, and visual references in all seven non-empty combinations. 
We start with data and modeling perspectives. On the data side, we construct OmniRSeg-70K by extending existing image–text–mask annotations with speech and category-matched visual references, yielding 69,853 samples across 26 categories with shared target masks. On the modeling side, we develop OmniRSeg, which maps available prompts into a common condition-token interface, allowing heterogeneous cues to jointly guide target-image feature extraction and mask prediction. By combining full-prompt and individual-prompt supervision with coordinated gradient updates, OmniRSeg enables multimodal collaboration while preserving the standalone capability of each modality. OmniRSeg achieves the best segmentation performance among the evaluated modality-specific methods. With all three prompts, it outperforms the strongest evaluated multimodal fusion baseline by 18.96 percentage points, while reducing computational overhead. Models and data are publicly available at
\url{https://github.com/xiaozhou-maker/OmniRSeg}.
\end{abstract}    
\section{Introduction}
\label{sec:intro}

\begin{figure}[t]
    \centering
    \includegraphics[width=\linewidth]{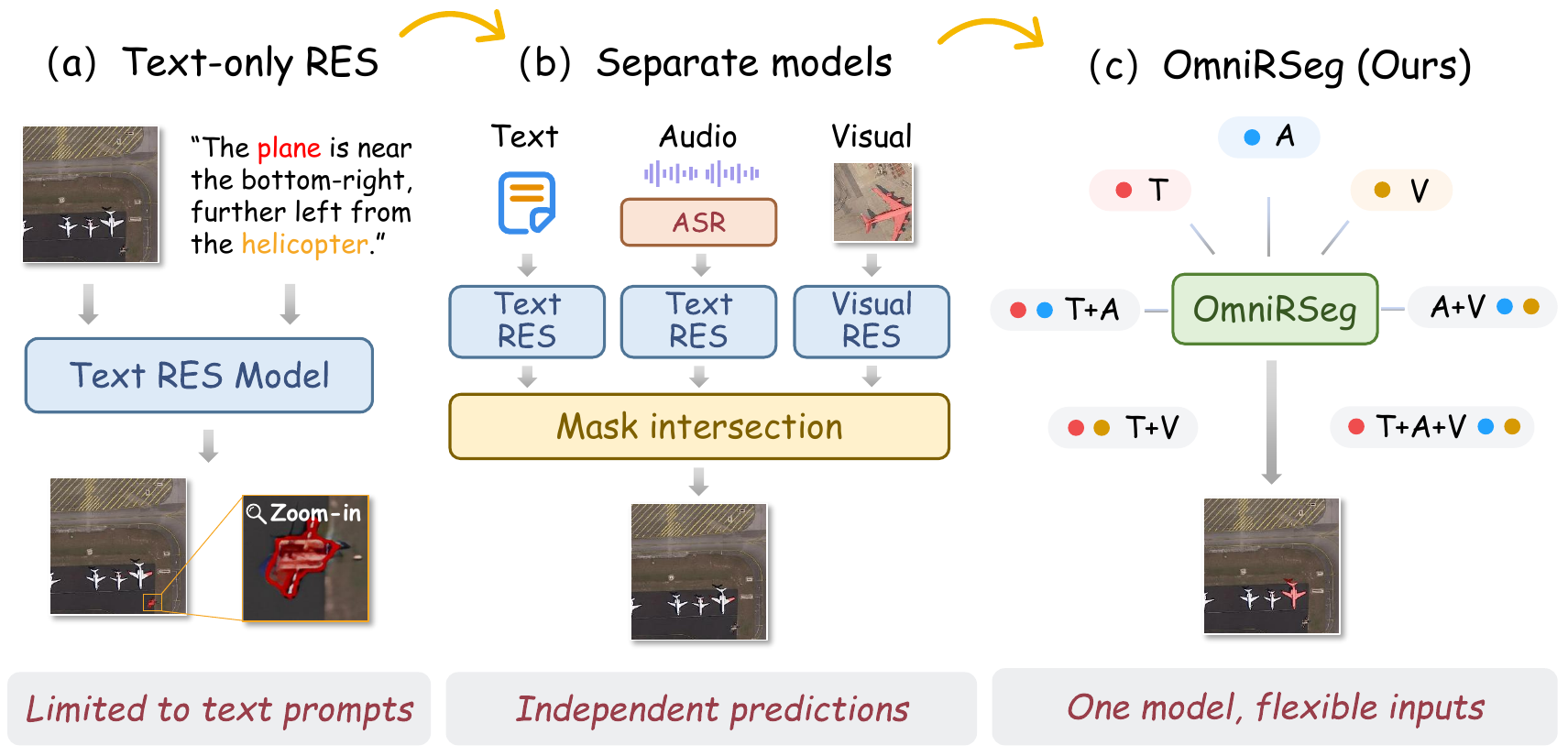}
    \caption{From text-only to omni referring expression segmentation in remote sensing. (a) Conventional methods segment targets from text descriptions. (b) A separate-model baseline processes different prompt types independently and combines their predicted masks. (c) OmniRSeg supports all seven non-empty combinations of text, speech, and visual reference prompts within one model.}
    \label{fig:fig1}
\end{figure}

Pixel-level masks provide a fundamental representation for unifying Earth observation tasks. They preserve fine-grained spatial information and can be converted into region- and image-level outputs~\cite{yao2025remotesam}, allowing different tasks to build on the same dense prediction. Conditioning mask prediction on a query further enables the model to determine what to recognize and segment from its semantic description. Remote sensing referring expression segmentation (RES) combines this semantic understanding with pixel-level localization, providing a common interface for perception tasks at different granularities.

Existing efforts have primarily developed this potential by expanding task coverage, while retaining text as the main referring input~\cite{yao2025remotesam,taourirte2026unirsseg,xin2026segearthr2}. In this paradigm, a written description is required to communicate the desired target, regardless of which supported task is performed, as illustrated in \cref{fig:fig1}(a). Users must therefore describe their targets in words even when another form of interaction would be more natural or convenient. This leaves a gap between unified model capabilities and natural user interaction.

Different application scenarios may require different ways of interacting with a segmentation model. Text is convenient when users can describe a target's category, attributes, or spatial relationships. When appearance is easier to demonstrate than describe, a visual example provides a direct alternative~\cite{liu2024sine,cuttano2026insid3}. Speech also offers an efficient way to express instructions when typing is inconvenient~\cite{shen2025cotalk}. These inputs may be used independently or combined to refer to the same target, and a model should support both. We therefore study omni RES, where one model supports text, speech, and visual references in all seven combinations.

Following these insights, we introduce \mbox{\textbf{OmniRSeg}}, an omni remote sensing RES model built on a common condition-token interface and a shared segmentation network. As illustrated in \cref{fig:fig1}(c), OmniRSeg supports all seven non-empty combinations of text, speech, and visual references within one model. Available prompts are encoded as condition tokens that guide target-image feature extraction and mask decoding, with speech encoded from its waveform. We combine full-prompt and individual-prompt supervision and adopt disentangled gradient learning~\cite{wei2025dgl} to coordinate their parameter updates, supporting joint prompt use while retaining standalone segmentation capabilities.

To support learning and evaluation across input configurations, we construct \textbf{OmniRSeg-70K}. We extend RRSISD~\cite{liu2024rmsin} and RISBench~\cite{dong2024risbench} with synthesized speech and category-matched visual references, preserving their referring expressions and target masks. The benchmark contains 69,853 referring samples across 26 categories. Shared target annotations support individual-prompt evaluation and comparisons across all seven prompt configurations on identical targets.

Extensive experimental results demonstrate that OmniRSeg achieves state-of-the-art segmentation performance among the evaluated modality-specific methods and substantially outperforms the evaluated multimodal fusion baselines. With all three prompts combined, OmniRSeg outperforms the strongest fusion baseline by 18.96 percentage points in mIoU on the common test subset, while reducing computational overhead relative to the evaluated separate-model pipeline.

The contributions are summarized as follows:

\begin{itemize}
    \item We propose \textbf{OmniRSeg}, an omni remote sensing RES model that supports all seven non-empty combinations of text, speech, and visual references through common condition tokens and shared mask prediction.
    \item We introduce \textbf{OmniRSeg-70K}, associating existing referring annotations with synthesized speech and category-matched visual references to support learning and evaluation across prompt configurations.
    \item Comprehensive evaluations demonstrate state-of-the-art performance among the evaluated modality-specific methods and substantial gains over multimodal fusion baselines, while retaining individual-prompt capabilities and reducing computational overhead.
\end{itemize}
\section{Related Work}
\label{sec:related_work}

\subsection{Remote Sensing RES}

Remote sensing RES addresses visual--linguistic alignment under substantial scale variations, arbitrary object orientations, and dense target distributions. RRSIS~\cite{yuan2024rrsis} introduces RefSegRS and language-guided cross-scale enhancement. RMSIN~\cite{liu2024rmsin} models scale and orientation variations, while CroBIM~\cite{dong2024risbench} employs bidirectional visual--linguistic interaction. Subsequent methods explore cross-modal alignment and target refinement~\cite{dlsa,gao2026dicor,zhang2026htvg}, as well as segmentation foundation-model adaptation~\cite{rong2026rs2sam2,chen2025rsrefseg2}.

Another line of work broadens the instructions and tasks supported by segmentation. GeoPixel~\cite{shabbir2025geopixel} connects language responses with pixel-level grounding, while SegEarth-R2~\cite{xin2026segearthr2} addresses varied granularities, target counts, reasoning requirements, and expressions. RemoteSAM~\cite{yao2025remotesam} uses referring segmentation as an interface for multiple perception tasks, and UniGeoSeg~\cite{ni2026unigeoseg} integrates referring, interactive, and reasoning segmentation. These studies expand segmentation from identifying described targets to supporting broader language-guided perception.

\subsection{Unified Promptable Segmentation}

\begin{figure*}[t]
    \centering
    \includegraphics[width=\textwidth]{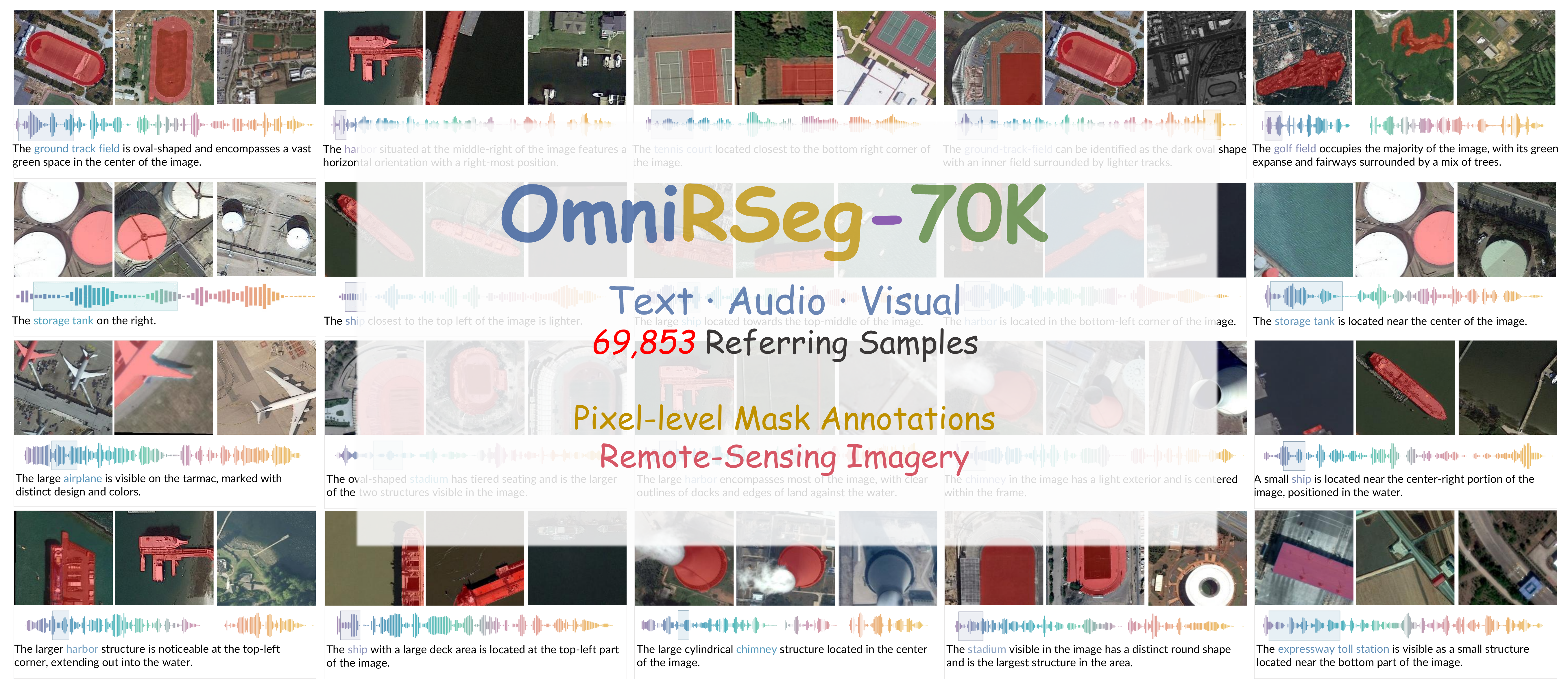}
    \caption{Overview of OmniRSeg-70K. Each sample associates a target image and its segmentation mask with a referring expression, a corresponding speech prompt, and a category-matched visual reference. The dataset supports individual prompt modalities and their combinations for remote sensing referring expression segmentation.}
    \label{fig:dataset}
\end{figure*}

Beyond task coverage, segmentation methods differ in how users specify targets. Text-based methods use image--language alignment~\cite{yang2025lavttpami,wang2022cris,yang2024remamber,zhang2024evfsam} or language-model-based segmentation and grounding~\cite{lai2024lisa,ren2024pixellm,zhang2024psalm,rasheed2024glamm}. Visual prompting uses annotated examples through pretrained segmenter adaptation~\cite{zhang2024persam,sun2024vrpsam}, in-context learning~\cite{wang2023seggpt,liu2024sine,meng2024segic}, or training-free feature matching~\cite{liu2023matcher,cuttano2026insid3}. UNICL-SAM~\cite{sheng2025uniclsam} further studies reference reliability. Speech facilitates more efficient communication of user intent. CoTalk~\cite{shen2025cotalk} demonstrates its efficiency in dense image-caption annotation, while AeroReformer2~\cite{li2026aeroreformer2} introduces a spoken-query benchmark and speech-conditioned segmentation network for aerial imagery.

Unified frameworks bring different prompt types into one model. CLIPSeg~\cite{luddecke2022clipseg} supports text and image prompts, and SEEM~\cite{zou2023seem} enables prompt composition. COSINE~\cite{liu2025cosine} combines open-vocabulary and in-context segmentation, while SAM3~\cite{carion2025sam3} supports concept segmentation from text and image exemplars. AnyRef~\cite{he2024anyref} accommodates text, box, image, and audio references. OmniSegNet~\cite{zheng2025omni} supports textual and visual referring. In remote sensing, SkySense-VITA~\cite{wu2026skysensevita} supports textual, visual, and fused prompts for optical and synthetic aperture radar imagery. Our work studies text, spoken instructions, and visual references in all seven combinations within a shared remote sensing segmentation model, with supervision and evaluation covering both individual and combined prompts.
\section{OmniRSeg-70K Dataset}
\label{sec:dataset}

\looseness=-1
We introduce OmniRSeg-70K to support learning and evaluation of omni remote sensing referring expression segmentation with text, speech, and visual reference prompts. As illustrated in \cref{fig:dataset}, we extend existing image--text--mask annotations with synthesized speech and category-matched visual references. The prompts share target segmentation annotations, enabling evaluation of individual prompts and their combinations.

\subsection{Dataset Integration}
\label{sec:dataset_sources}

We build upon RRSISD~\cite{liu2024rmsin} and RISBench~\cite{dong2024risbench}, preserving their referring expressions and pixel-level target annotations. RRSISD covers 20 categories and seven attribute types, with diverse object scales and orientations. RISBench provides broader semantic coverage with 26 categories and spatial resolutions of 0.1--30 meters. These datasets supply varied target appearances and spatial descriptions for constructing different prompt forms. We map their category names to a unified taxonomy of 26 classes and standardize image--expression--mask associations.

\subsection{Audio Prompt Generation}
\label{sec:dataset_speech}

We synthesize speech from the original English referring expressions using Qwen3-TTS VoiceDesign~\cite{hu2026qwen3-tts}. Voice-style descriptions sampled from ParaSpeechCaps~\cite{diwan2025paraspeechcaps} serve as synthesis instructions to vary vocal delivery. Each generated utterance is associated with the target mask of its source expression.

To simulate acoustic interference during speech interaction, we mix synthesized clean speech with environmental sounds from FSD50K~\cite{fonseca2021fsd50k}. Noise is resampled to the speech sampling rate and duration-matched by random cropping or repetition. RMS-based amplitude scaling sets the SNR uniformly between 5 and 20 dB. The mixture is level-normalized and rescaled when needed to avoid clipping. We retain clean and noisy versions with the same target annotation, controlling the proportion of noisy samples independently of the SNR.

\subsection{Visual Reference Construction}
\label{sec:dataset_visual}

\noindent\textbf{Combined Prompts.}
For prompt combinations involving visual input, we pair each target sample with a same-category reference image and its object mask. The reference supplies an appearance example, while text or speech provides the original referring description. Reference images are sampled from the same data split as the target, excluding the target image itself.

\noindent\textbf{Visual-only Prompts.}
A category-matched reference alone may not distinguish instances identified by position or spatial relationships in the original expression. We therefore construct a visual-identifiable subset for visual-only training and evaluation. Specifically, RemoteSAM~\cite{yao2025remotesam} estimates the number of objects belonging to the target category in each target image, and we retain samples with an estimated count of exactly one. This model-based filtering reduces ambiguity among competing instances without changing the original target mask.

\subsection{Dataset Statistics}
\label{sec:dataset_protocol}

We check image--expression--mask associations, audio-file availability and category consistency, excluding incomplete or invalid records. OmniRSeg-70K contains 69,853 referring samples across 26 categories. It supports seven prompt configurations, namely text ($T$), audio ($A$), visual reference ($V$), $T{+}A$, $T{+}V$, $A{+}V$, and $T{+}A{+}V$. Visual-only evaluation uses the filtered subset described above. For controlled comparisons, all seven configurations are evaluated on the same eligible test samples.

\section{OmniRSeg}
\label{sec:method}

We propose OmniRSeg for remote sensing RES, using a common condition-token interface and shared prediction network to support all seven non-empty combinations of text, speech, and visual prompts.

\subsection{Model Architecture}
\label{sec:method_architecture}

\begin{figure}[t]
    \centering
    \includegraphics[width=\linewidth]{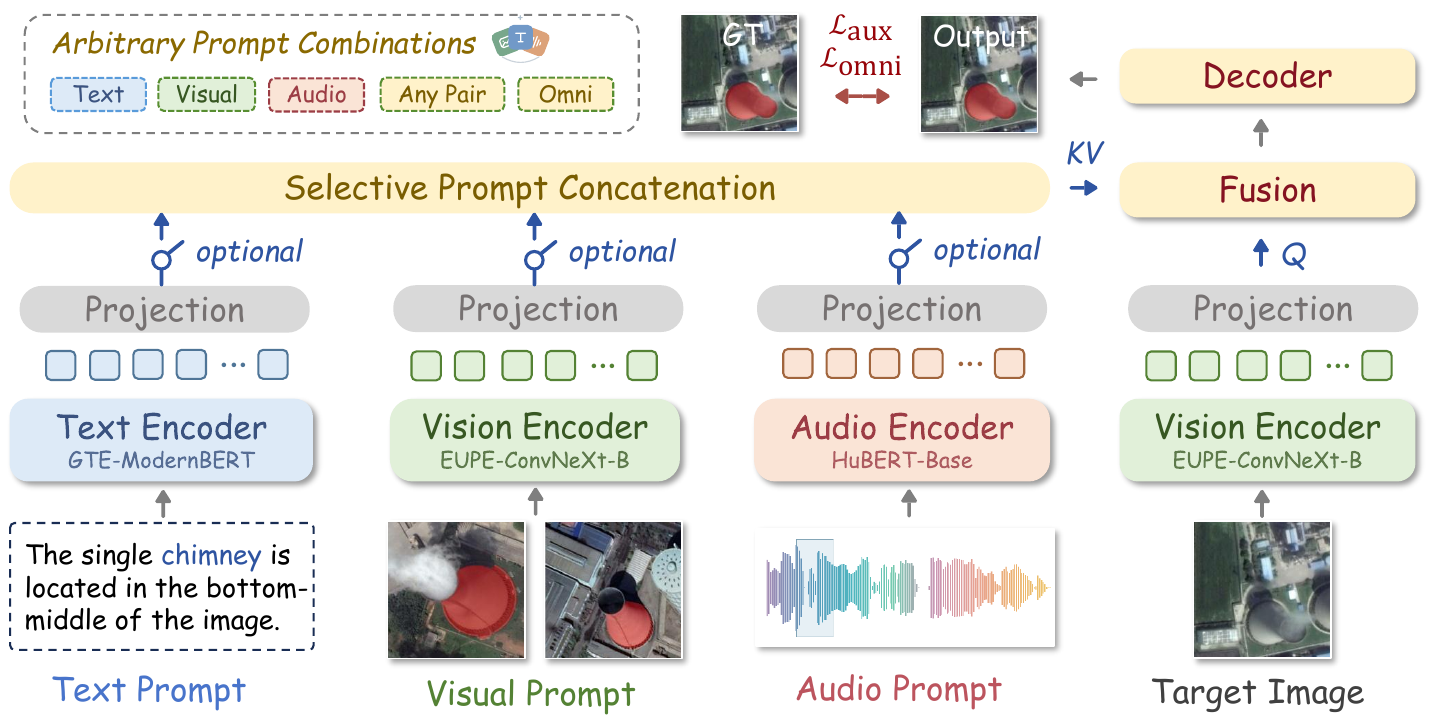}
    \caption{Architecture of OmniRSeg. Modality-specific encoders map text, speech, and visual references into a common condition-token interface, supporting individual prompts and their arbitrary combinations. The available tokens condition target-image feature extraction, and a shared mask decoder predicts the referred region.}
    \label{fig:backbone}
\end{figure}

Given an image $I\in\mathbb{R}^{H\times W\times3}$, OmniRSeg predicts a binary mask from a non-empty prompt set $S\subseteq\{T,A,V\}$. Here, $T$ is a textual expression, $A$ a speech waveform, and $V=(I_r,M_r)$ a reference image and object mask. As shown in \cref{fig:backbone}, an EUPE-pretrained ConvNeXt-B~\cite{zhu2026eupe} is shared between target and reference encoding.

At backbone stage $\ell$, image features query condition tokens $Z_S$ with validity mask $b_S$ through
\begin{equation}
    C_\ell=\operatorname{softmax}\!\left(
    \frac{Q_\ell K_\ell^\top}{\sqrt{c_\ell}}
    +\Delta(b_S)\right)V_\ell,
    \label{eq:omniris_condition_attention}
\end{equation}
where $Q_\ell$ denotes projected and normalized image queries, $K_\ell$ and $V_\ell$ are masked condition-token projections, and $c_\ell$ is the key dimension. The additive mask $\Delta(b_S)$ suppresses invalid tokens. Projected attention features modulate visual features through multiplicative fusion and gated residual updates before subsequent stages.

The conditioned features are decoded as
\begin{equation}
    O_S=\operatorname{Up}_{H,W}
    \!\left[D\bigl(\mathcal{F}(I;Z_S,b_S)\bigr)\right],
    \label{eq:omniris_decoding}
\end{equation}
where $\mathcal{F}$ returns four feature maps, $D$ combines them through upsampling, concatenation, and convolutional refinement, and $\operatorname{Up}_{H,W}$ restores the input resolution. Foreground--background classification of the two-channel logits $O_S$ yields the binary mask.

\begin{table*}[t]
\caption{Comparison across seven prompt configurations on the same visual-identifiable test subset of OmniRSeg-70K. $T$, $V$, and $A$ denote text, visual, and audio prompts, respectively. Baselines use the listed text segmentation method, Whisper-Base (WB)~\cite{radford2023whisper} for transcription, and INSID3~\cite{cuttano2026insid3} for visual references. Branch masks are intersected for combined prompts. Best results are \textbf{bold}.}
\label{tab:prompt_combinations}
\centering
\small
\setlength{\tabcolsep}{4pt}
\renewcommand{\arraystretch}{1.0}
\begin{tabularx}{\textwidth}{l*{14}{>{\centering\arraybackslash}X}}
\toprule
Methods & \multicolumn{2}{c}{$\mathrm{T}$} & \multicolumn{2}{c}{$\mathrm{V}$} & \multicolumn{2}{c}{$\mathrm{A}$} & \multicolumn{2}{c}{$\mathrm{T{+}V}$} & \multicolumn{2}{c}{$\mathrm{T{+}A}$} & \multicolumn{2}{c}{$\mathrm{A{+}V}$} & \multicolumn{2}{c}{$\mathrm{T{+}A{+}V}$} \\
\cmidrule(lr){2-3}\cmidrule(lr){4-5}\cmidrule(lr){6-7}\cmidrule(lr){8-9}\cmidrule(lr){10-11}\cmidrule(lr){12-13}\cmidrule(lr){14-15}
{\scriptsize(+ WB + INSID3)} & \textit{mIoU} & \textit{oIoU} & \textit{mIoU} & \textit{oIoU} & \textit{mIoU} & \textit{oIoU} & \textit{mIoU} & \textit{oIoU} & \textit{mIoU} & \textit{oIoU} & \textit{mIoU} & \textit{oIoU} & \textit{mIoU} & \textit{oIoU} \\
\midrule
RMSIN~\cite{liu2024rmsin} & 69.25 & 72.96 & 44.80 & 50.22 & 69.15 & 72.84 & 55.43 & 60.83 & 69.04 & 72.66 & 55.30 & 60.65 & 55.21 & 60.52 \\
RemoteSAM~\cite{yao2025remotesam} & \underline{79.22} & \underline{83.09} & 44.80 & 50.22 & \underline{78.06} & \underline{80.42} & \underline{61.19} & \underline{68.46} & \underline{78.21} & \underline{82.41} & \underline{60.39} & \underline{67.90} & \underline{60.36} & \underline{67.89} \\
RS2-SAM2~\cite{rong2026rs2sam2} & 73.96 & 77.64 & 44.80 & 50.22 & 73.48 & 77.26 & 58.43 & 64.62 & 73.39 & 77.01 & 58.09 & 64.25 & 58.02 & 64.04 \\
DLSA~\cite{dlsa} & 70.43 & 73.93 & 44.80 & 50.22 & 70.07 & 73.78 & 56.26 & 61.63 & 70.04 & 73.71 & 56.00 & 61.54 & 55.93 & 61.42 \\
RSRefSeg2~\cite{chen2025rsrefseg2} & 73.26 & 74.37 & 44.80 & 50.22 & 71.66 & 71.38 & 57.48 & 61.61 & 71.13 & 70.69 & 56.41 & 59.37 & 55.89 & 58.65 \\
DiCoR~\cite{gao2026dicor} & 76.73 & 81.48 & 44.80 & 50.22 & 76.51 & 80.92 & 60.11 & 67.57 & 76.43 & 81.09 & 60.01 & 67.30 & 59.87 & 67.24 \\
\midrule
\rowcolor{blue!8}
\textbf{OmniRSeg (Ours)} & \textbf{79.23} & \textbf{83.28} & \textbf{76.12} & \textbf{80.49} & \textbf{79.03} & \textbf{83.32} & \textbf{78.81} & \textbf{83.14} & \textbf{79.31} & \textbf{83.44} & \textbf{78.00} & \textbf{83.30} & \textbf{79.32} & \textbf{83.46} \\
\bottomrule
\end{tabularx}
\end{table*}

\subsection{Unified Prompt Encoding}
\label{sec:method_encoding}

Each prompt produces tokens $Z_m\in\mathbb{R}^{N_m\times d}$ and a validity mask $b_m\in\{0,1\}^{N_m}$, where $N_m$ is the token count and $d=768$.

\noindent\textbf{Text and Audio Prompts.} For $m\in\{T,A\}$, we write $Z_m=P_m(H_m(x_m))$, with $x_T=T$ and $x_A=A$. The backbones $H_T$ and $H_A$ are GTE-ModernBERT~\cite{zhang2024mgte,li2023towards} and HuBERT~\cite{hsu2021hubert}. Both projections apply layer normalization, followed by a linear layer for text and a two-layer MLP with GELU for speech. We retain contextual text and temporal speech sequences, masking padded positions. Speech is encoded directly without transcription.

\noindent\textbf{Visual Reference Prompts.} We crop $I_r$ and $M_r$ around the mask-derived bounding box with a context margin and encode the crop using the shared image backbone without prompt conditioning. Let $F_\ell^r$ and $M_\ell^r$ denote reference features and the resized reference mask at stage $\ell$. For a pooling region $\Omega_{\ell,k}$ with sufficient foreground support, the visual token is
\begin{equation}
    z_{\ell,k}=P_\ell\!\left(
    \frac{\sum_{p\in\Omega_{\ell,k}}M_\ell^r(p)F_\ell^r(p)}
         {\sum_{p\in\Omega_{\ell,k}}M_\ell^r(p)}
    \right),
    \label{eq:omniris_visual_pooling}
\end{equation}
where $P_\ell$ projects pooled features to dimension $d$. Four grid regions at each of the second and third stages produce eight local tokens, while a global region at the final stage produces one object-level token. Together, these form $Z_V$, with $b_V$ marking valid pooling regions.

\noindent\textbf{Prompt Composition.} Available tokens are concatenated in the fixed order $T,A,V$:
\begin{equation}
    Z_S=\operatorname{Concat}_{m\in S}(Z_m).
    \label{eq:omniris_composition}
\end{equation}
Validity masks follow the same order to form $b_S$, and unavailable prompts contribute no tokens. All configurations use the same prediction parameters.

\subsection{Training Objectives}
\label{sec:method_training}

To retain standalone capabilities during joint learning, each iteration uses a full-prompt pass and one auxiliary single-prompt pass, cycling through $T,A,V$. We adopt disentangled gradient learning (DGL)~\cite{wei2025dgl} to coordinate their updates. Two-prompt configurations use the shared token interface at inference without additional fine-tuning.

\noindent\textbf{Segmentation Supervision.} Full-prompt and auxiliary predictions are supervised by
\begin{equation}
    \begin{aligned}
        \mathcal{L}_{\mathrm{omni}}
        &=\ell_{\mathrm{joint}}(O_{\mathrm{omni}},M),\\
        \mathcal{L}_m
        &=\frac{1}{|\mathcal{B}_m|}
        \sum_{i\in\mathcal{B}_m}
        \ell_{\mathrm{aux}}(O_m^{(i)},M^{(i)}),
    \end{aligned}
    \label{eq:omniris_training_objectives}
\end{equation}
where $M$ is the target mask, and $O_{\mathrm{omni}}$ and $O_m$ are full-prompt and single-prompt logits. Both losses combine cross-entropy and Dice terms with coefficients 0.9 and 0.1. The set $\mathcal{B}_m$ includes all batch samples for text and speech, but only visual-identifiable samples for visual supervision (Sec.~\ref{sec:dataset_visual}). We set $\mathcal{L}_m=0$ for an empty eligible set.

\begin{figure}[t]
    \centering
    \includegraphics[width=\linewidth]{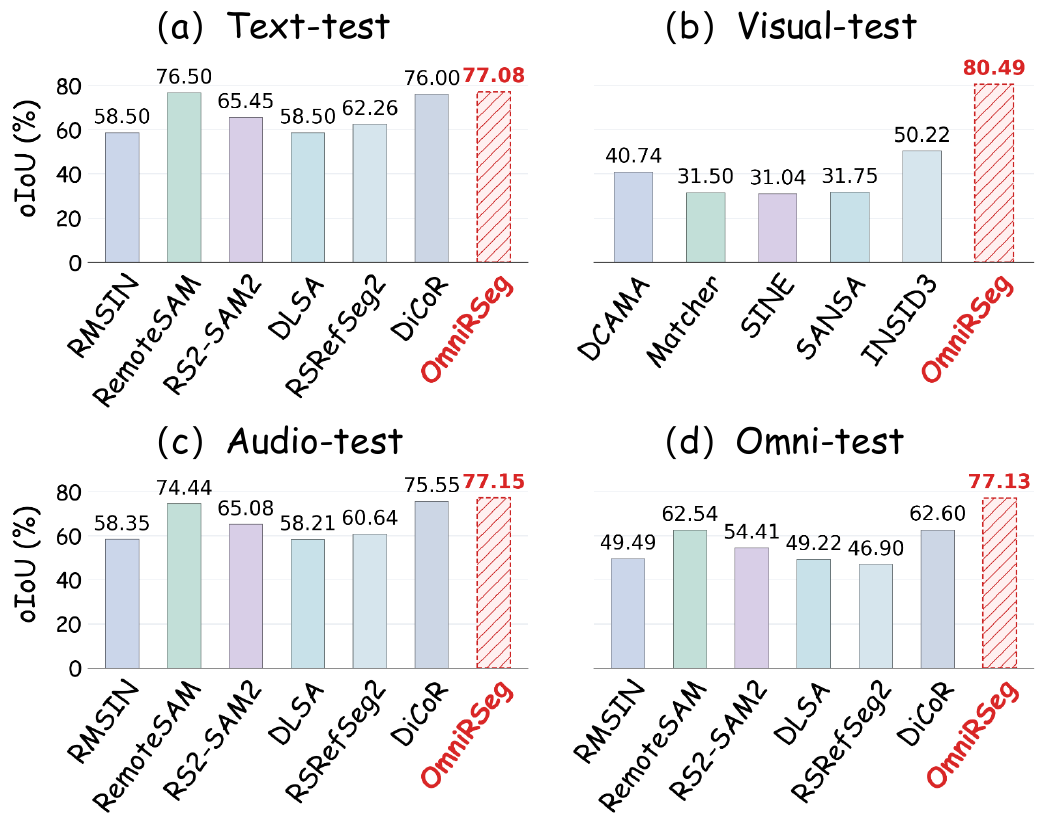}
    \caption{Comparison with modality-specific methods and their multimodal combinations on OmniRSeg-70K. Omni-test uses all three prompts ($T{+}A{+}V$).}
    \label{fig:main-exp}
\end{figure}

\noindent\textbf{Disentangled Gradient Learning.} We separate trainable parameters into prompt-specific parameters $\theta_P$, shared visual feature-extraction parameters $\theta_I$, and interaction and decoder parameters $\theta_Q$. DGL stops full-prompt gradients at the condition-token interface and discards auxiliary gradients to $\theta_Q$. The retained gradient is
\begin{equation}
    g=\mathcal{R}_{I,Q}\nabla_\theta\mathcal{L}_{\mathrm{omni}}
    +\lambda\mathcal{R}_{P,I}\nabla_\theta\mathcal{L}_m,
    \label{eq:omniris_gradient_routing}
\end{equation}
where $\theta=(\theta_P,\theta_I,\theta_Q)$ and $\mathcal{R}_U$ retains only gradient entries for the indexed parameter groups. Shared visual stages receive both objectives, with $\lambda$ scaling the auxiliary contribution. Auxiliary passes are training-only, and inference requires one forward pass.

\section{Experiments}
\label{sec:experiments}

\looseness=-1
We first describe the experimental setup in Sec.~\ref{sec:implementation}. Sec.~\ref{sec:main_results} evaluates prompt composition on a common subset, followed by segmentation performance on the complete task-specific test sets. Sec.~\ref{sec:ablations} examines the training strategy, encoder choices, and noise augmentation. Finally, Sec.~\ref{sec:further_analysis} analyzes parameter efficiency, speech interaction efficiency, and visual reference reliability, followed by qualitative results.

\subsection{Implementation Details}
\label{sec:implementation}

\noindent\textbf{Evaluation Protocols.}
We use the predefined partitions of OmniRSeg-70K. All seven prompt combinations are evaluated on the same visual-identifiable subset defined in Sec.~\ref{sec:dataset}, isolating the effect of prompt availability. Specialist comparisons additionally evaluate text, audio, and full-prompt segmentation on their complete test sets; visual-only evaluation retains the same subset. Full-prompt input uses all three modalities ($T{+}A{+}V$). The main experiments use 25\% noisy speech samples. We report mIoU and oIoU.

\begin{figure}[t]
    \centering
    \includegraphics[width=\linewidth]{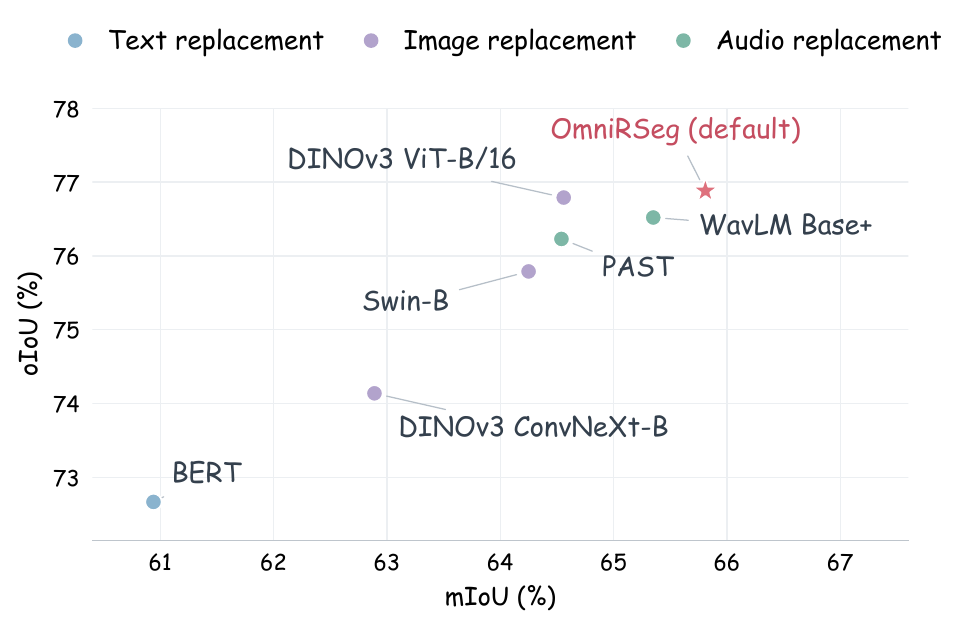}
    \caption{Ablation of encoder choices on Omni-RRSISD under full-prompt inference. Each variant replaces one encoder while keeping the others fixed. The default configuration (red star) uses GTE-ModernBERT, EUPE-ConvNeXt-B, and HuBERT-Base for text, image, and audio, respectively.}
    \label{fig:encoder}
\end{figure}

\begin{figure}[t]
    \centering
    \includegraphics[width=\linewidth]{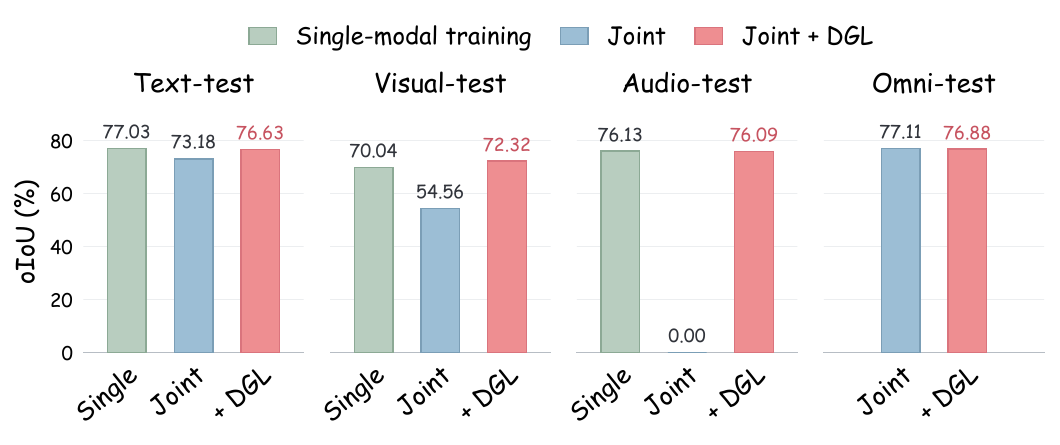}
    \caption{Ablation of training strategies on Omni-RRSISD. Single denotes training with the corresponding prompt modality, while Joint uses text, visual, and audio prompts together. Omni-test uses all three prompts. DGL improves individual-prompt performance.}
    \label{fig:dgl}
\end{figure}

\noindent\textbf{Model Configuration.}
OmniRSeg uses EUPE-ConvNeXt-B, GTE-ModernBERT-Base, and HuBERT-Base for image, text, and audio encoding. Images are resized to $896{\times}896$.
One trained model supports all seven prompt configurations without additional fine-tuning. Noise experiments vary the noisy-sample ratio while keeping the noise generation procedure fixed.

\subsection{Evaluations of Omni RES}
\label{sec:main_results}

\noindent\textbf{Evaluation across Prompt Combinations.} We first evaluate whether one trained model supports different prompt combinations. Tab.~\ref{tab:prompt_combinations} compares all seven configurations on identical target samples. OmniRSeg achieves the highest mIoU and oIoU across all configurations without additional fine-tuning. With all three prompts, it reaches 79.32\% mIoU, surpassing the strongest multimodal fusion baseline by 18.96\%. OmniRSeg also retains performance close to its text-only result under full prompts, while the strongest fusion baseline loses accuracy after combining its branches. The largest gains occur in configurations containing visual references, demonstrating the advantage over the evaluated separate-model fusion baselines.

\noindent\textbf{Comparison with Modality-Specific Methods.} Beyond the controlled composition comparison, we evaluate segmentation quality against modality-specific methods and their multimodal combinations. Text, audio, and full-prompt evaluation extends to the complete test sets, while visual-only evaluation retains the eligible subset. As shown in Fig.~\ref{fig:main-exp}, OmniRSeg achieves the highest mIoU and oIoU in both text and speech settings among the compared methods. For visual-only segmentation, it surpasses INSID3 by 31.32\% in mIoU. Under full-prompt input, it achieves 70.21\% mIoU, with a 22.47\% absolute gain over the strongest multimodal fusion baseline. These results demonstrate state-of-the-art segmentation performance across the evaluated prompt settings on OmniRSeg-70K.

\begin{figure}[t]
    \centering
    \includegraphics[width=\linewidth]{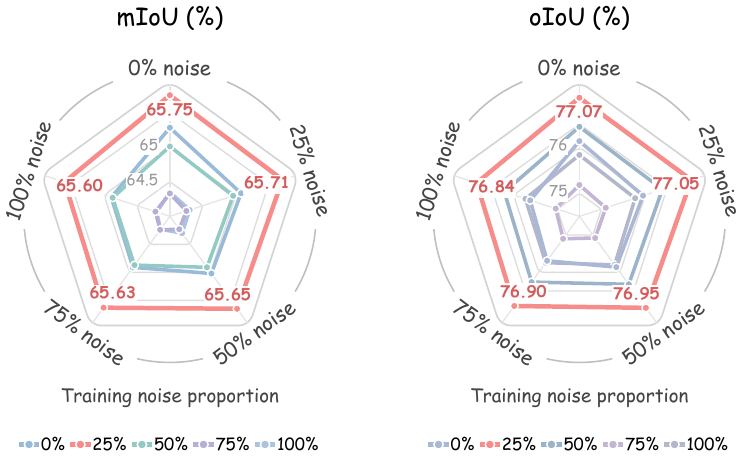}
    \caption{Ablation of audio noise augmentation on Omni-RRSISD. Each curve represents a proportion of noisy training samples, and each axis denotes a proportion of noisy test samples. Training with 25\% noisy samples achieves the highest mIoU and oIoU across all evaluated test conditions.}
    \label{fig:noise}
\end{figure}

\begin{table*}[t]
\centering
\caption{Interaction latency and parameter efficiency. WB denotes Whisper-Base~\cite{radford2023whisper}. Params denote active parameters. Compute includes ASR and segmentation inference. E2E additionally includes user input time.}
\label{tab:interaction_efficiency}
\setlength{\tabcolsep}{12pt}
\renewcommand{\arraystretch}{0.8}
\resizebox{\textwidth}{!}{%
\begin{tabular}{l*{10}{c}}
\toprule
\multirow{2}{*}{Method} & \multicolumn{3}{c}{Params (M)} & \multicolumn{5}{c}{Latency (ms)} & \multirow{2}{*}{oIoU} & \multirow{2}{*}{mIoU} \\
\cmidrule(lr){2-4}\cmidrule(lr){5-9}
& ASR & RES & Total$\downarrow$ & Input & ASR & Inf. & Compute$\downarrow$ & E2E$\downarrow$ & & \\
\midrule
Text-RES & -- & 285 & 285 & 15631 & -- & 53 & 53 & 15684 & 77.08 & 70.12 \\
WB + Text-RES & 72 & 285 & 357 & 4292 & 54 & 53 & 107 & 4399 & 76.78 & 69.75 \\
Audio-RES & -- & 231 & 231 & 4292 & -- & 57 & 57 & 4349 & 77.15 & 69.92 \\
\bottomrule
\end{tabular}}
\end{table*}

\subsection{Ablation Studies}
\label{sec:ablations}

We conduct ablation studies to examine unimodal capability preservation, and audio noise augmentation.

\noindent\textbf{Ablation of Encoders.} We replace one encoder at a time while keeping the others fixed and evaluate full-prompt segmentation on Omni-RRSISD. In Tab.~\ref{fig:encoder}, the default configuration achieves the highest mIoU and oIoU among the evaluated settings. Replacing GTE-ModernBERT with BERT reduces mIoU by 4.87\%. EUPE-ConvNeXt-B outperforms Swin-B and both DINOv3 variants, while HuBERT-Base slightly outperforms PAST and WavLM Base+. These comparisons support our default encoder configuration.

\noindent\textbf{Training Strategy.} Tab.~\ref{fig:dgl} compares unimodal training, joint training, and joint training with disentangled gradient learning. Joint training achieves strong full-prompt performance, but audio-only mIoU drops to 0.03\%, showing that accurate combined-prompt prediction does not ensure individual-prompt capability. Disentangled gradient learning restores audio-only mIoU to 64.71\% and improves text-only and visual-only performance, while maintaining similar full-prompt accuracy. These results support the training strategy for preserving individual-prompt capabilities.

\noindent\textbf{Audio Noise Augmentation.} Tab.~\ref{fig:noise} compares training noise ratios under varying test noise conditions. Training with 25\% noisy samples achieves the best mIoU and oIoU across all evaluated conditions. With fully noisy test inputs, it reaches 65.60\% mIoU, a 0.71\% absolute gain over clean-only training. Higher training noise ratios reduce performance on both clean and noisy inputs, supporting moderate augmentation under the evaluated acoustic conditions.

\begin{table}[t]
\caption{Comparison on region- and image-level downstream tasks. Visual grounding on RSVG is evaluated using $\mathrm{AP}_{50}$, while multi-label classification on DIOR and object counting on DOTAv2 use accuracy. All scores are reported in percentages.}
\label{tab:downstream_tasks}
\centering
\small
\setlength{\tabcolsep}{1pt}
\renewcommand{\arraystretch}{0.9}
\begin{tabularx}{\columnwidth}{lc
    >{\hsize=1.25\hsize\linewidth=\hsize\centering\arraybackslash}X
    *{2}{>{\hsize=.875\hsize\linewidth=\hsize\centering\arraybackslash}X}}
\toprule
\multirow{2}{*}{Method} & \multirow{2}{*}{Pub.} & \multicolumn{1}{c}{Region-level} & \multicolumn{2}{c}{Image-level} \\
\cmidrule(lr){3-3}\cmidrule(lr){4-5}
& & {\footnotesize RSVG} & {\footnotesize DIOR} & {\footnotesize DOTAv2} \\
\midrule
MiniCPM-V~\cite{hu2024minicpm}       & arXiv24 & --   & 8.0  & 26.0 \\
MiniGPT-v2~\cite{chen2023minigptv2}    & arXiv23 & 46.6 & 16.0 & 24.8 \\
Qwen-VL-Chat~\cite{bai2023qwenvlchat}      & arXiv23 & 44.8 & 17.0 & --   \\
Sphinx~\cite{lin2023sphinx}            & arXiv23 & --   & 19.0 & 25.7 \\
LLaVA-1.5~\cite{liu2024llava1.5}        & CVPR24  & --   & 35.0 & 22.1 \\
RemoteCLIP~\cite{liu2024remoteclip}    & TGRS24  & --   & 59.0 & --   \\
GeoChat~\cite{kuckreja2024geochat}     & CVPR24  & --   & 65.0 & 24.0 \\
LHRS-Bot~\cite{muhtar2402lhrs}      & ECCV24  & \underline{73.5} & 35.0 & 24.4 \\
EarthDial~\cite{soni2025earthdial}     & CVPR25  & 42.0 & --   & 20.9 \\
Falcon~\cite{yao2025falcon}            & arXiv25 & 56.9 & \underline{87.0} & -- \\
SkyMoE~\cite{liu2026skymoe}            & AAAI26  & 42.5 & --   & \underline{26.4} \\
\midrule
\rowcolor{blue!8}
\textbf{Ours} & -- & \textbf{74.6} & \textbf{91.0} & \textbf{28.4} \\
\bottomrule
\end{tabularx}
\end{table}

\subsection{Further Analysis}
\label{sec:further_analysis}

\noindent\textbf{Can Speech Improve Interaction Efficiency?}
We examine whether speech shortens interaction time while maintaining segmentation accuracy. Tab.~\ref{tab:interaction_efficiency} compares three OmniRSeg routes. Text-RES and Audio-RES use text-only and audio-only input, respectively, while WB + Text-RES uses Whisper-Base transcripts as text input. All routes convey identical referring expressions. Text entry time is estimated from expression length at a fixed typing rate, while speech input time follows audio duration. Direct audio reduces estimated end-to-end latency by 72.3\% compared with typing, with comparable segmentation accuracy, mainly through shorter input time.

By eliminating transcription, direct audio reduces computational latency by 46.7\% compared with the ASR cascade while achieving higher mIoU and oIoU. It also uses fewer active parameters, lowering computational and parameter costs for speech-based interaction.

\begin{figure}[t]
    \centering
    \includegraphics[width=\linewidth]{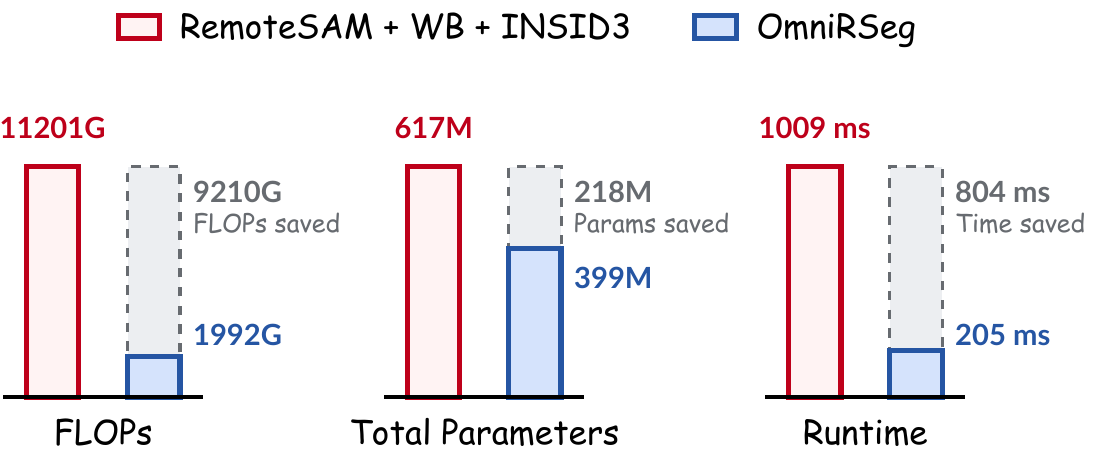}
    \caption{Comparison of FLOPs, total parameters, and runtime between OmniRSeg and the Whisper-Base + RemoteSAM + INSID3 pipeline under full-prompt ($T{+}A{+}V$) inference.}
    \label{fig:effiency}
\end{figure}

\begin{figure*}[t]
    \centering
    \includegraphics[width=\textwidth]{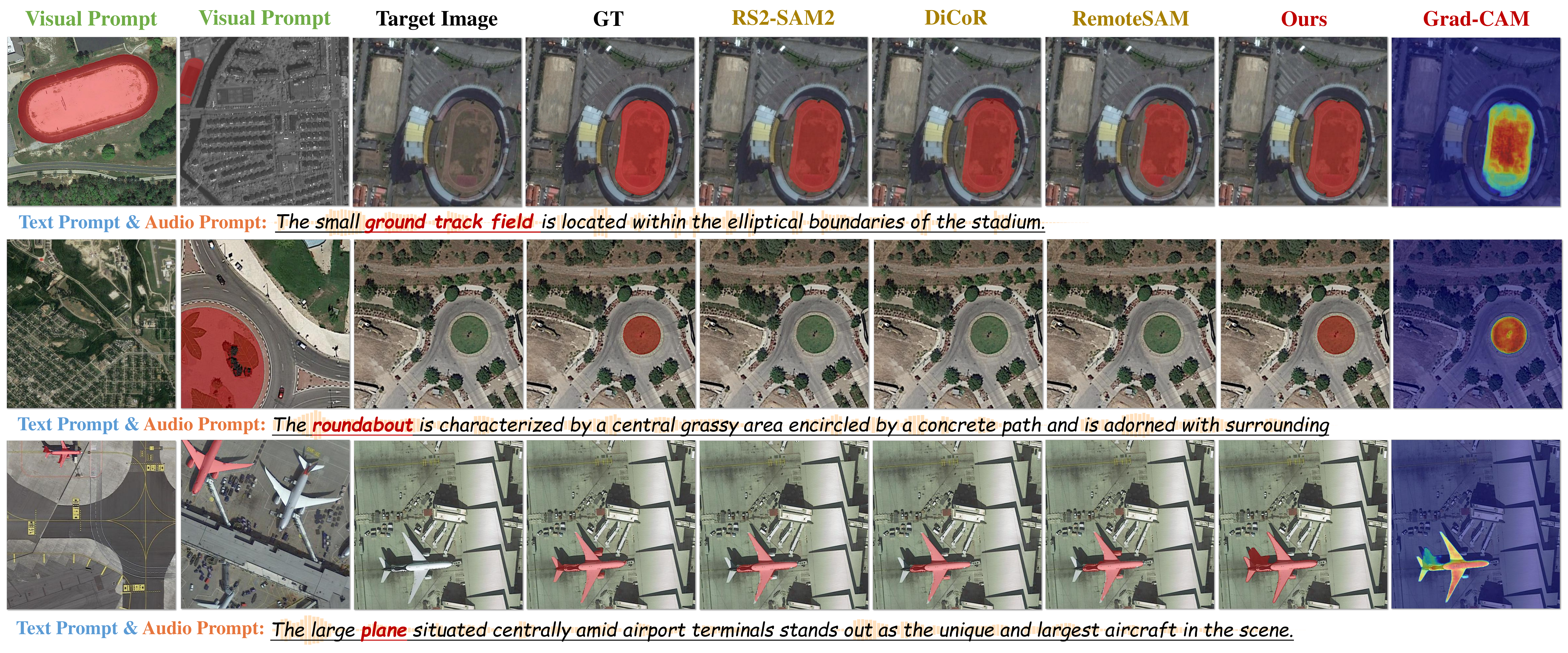}
    \caption{Qualitative comparison on OmniRSeg-70K. Each example includes visual references, a target image, and a referring expression provided as text and speech. Predictions from the evaluated multi-model fusion baselines and OmniRSeg are shown alongside Grad-CAM visualizations and ground-truth masks (GT). Red overlays indicate reference objects and segmentation masks.}
    \label{fig:result}
\end{figure*}

\noindent\textbf{Can OmniRSeg Do Other Tasks?} Having established segmentation performance across prompt configurations, we examine whether OmniRSeg can extend to Earth observation tasks beyond pixel-level segmentation. Following the downstream conversion strategy of RemoteSAM~\cite{yao2025remotesam}, we derive task-specific outputs by (1) converting predicted masks into enclosing bounding boxes for region-level localization (visual grounding on RSVG); (2) pooling category-conditioned foreground probabilities to determine category presence (multi-label classification on DIOR); and (3) filtering and counting mask-derived object regions (object counting on DOTAv2). These conversions retain the spatial predictions of segmentation while expressing them at the granularity required by each task.

Tab.~\ref{tab:downstream_tasks} compares OmniRSeg using text, speech, and visual prompts with methods using text prompts. OmniRSeg achieves 91.0\% classification accuracy and 28.4\% counting accuracy, exceeding Falcon and SkyMoE by 4.0 and 2.0 percentage points, respectively. These results demonstrate that mask-based prediction extends omni referring inputs to region- and image-level tasks.

\noindent\textbf{Model Computational Efficiency.} Fig.~\ref{fig:effiency} compares full-prompt inference of OmniRSeg with the Whisper-Base, RemoteSAM, and INSID3 pipeline. OmniRSeg reduces FLOPs by 82.2\% and parameters by 35.3\%, with runtime decreasing from 1,009\,ms to 205\,ms, a $4.9{\times}$ speedup. Shared target-image feature extraction and mask decoding avoid repeated computation across independent segmentation branches. Total parameter counts include frozen modules, with shared components counted once.

\begin{table}[t]
\caption{Stability under visual reference selection.
Default and Random report mIoU (\%) with default and
random references. Std. measures the mean per-target
IoU standard deviation across five random same-category
references.}
\label{tab:visual_reference_stability}
\centering
\small
\setlength{\tabcolsep}{5pt}
\renewcommand{\arraystretch}{0.8}
\begin{tabularx}{\columnwidth}{
    lc*{3}{>{\centering\arraybackslash}X}}
\toprule
\multirow{2}{*}{Method}
 & \multirow{2}{*}{Modalities}
 & \multicolumn{3}{c}{Visual-test} \\
\cmidrule(lr){3-5}
 & & \textit{Default}$\uparrow$
   & \textit{Random}$\uparrow$
   & \textit{Std.}$\downarrow$ \\
\midrule
\multirow{3}{*}{\shortstack[l]{RemoteSAM\\+WB+INSID3}}
 & $\mathrm{V}$ & 44.80 & 44.83 & 15.39 \\
 & $\mathrm{T{+}V}$ & 61.19 & 60.84 & 18.46 \\
 & $\mathrm{T{+}A{+}V}$ & 60.36 & 60.07 & 18.18 \\
\midrule
\rowcolor{blue!8}
 & $\mathrm{V}$ & 76.12 & 75.60 & 3.31 \\
\rowcolor{blue!8}
 & $\mathrm{T{+}V}$ & 78.81 & 78.77 & 0.54 \\
\rowcolor{blue!8}
\multirow{-3}{*}{OmniRSeg}
 & $\mathrm{T{+}A{+}V}$ & 79.32 & 79.30 & 0.24 \\
\bottomrule
\end{tabularx}
\end{table}

\noindent\textbf{Visual Reference Stability.} Tab.~\ref{tab:visual_reference_stability} evaluates five random same-category references per target, keeping other inputs fixed. We report average accuracy and per-target variability, since similar scores may conceal prediction changes. With full prompts, OmniRSeg maintains 79.30\% mIoU with a mean per-target IoU standard deviation of 0.24, versus 18.18 for the intersection baseline. Its variability decreases from visual-only to text--visual and full-prompt input. These results suggest accurate segmentation with reduced sensitivity to sampled same-category references.

\noindent\textbf{Qualitative Results.} Fig.~\ref{fig:result} compares method predictions. For the ground track field and aircraft, OmniRSeg produces more complete masks with better-aligned boundaries. For the grassy roundabout, the multi-model fusion baselines miss the target entirely. Under mask intersection, targets omitted by one branch cannot be recovered by other branches. OmniRSeg recovers this target, with Grad-CAM responses concentrated on the target regions.

\section{Limitations}
\label{sec:limitations}

Our study investigates input unification through text, speech, and visual references alongside mask-based task unification. Evidence is bounded by the referring data and downstream tasks evaluated. Synthesized speech may not fully reflect the variability of naturally spoken referring instructions. Future work could broaden the semantic and application coverage of the benchmark, including human-recorded instructions, and examine how effectively the shared segmentation interface accommodates increasing diversity in referring inputs and Earth observation tasks.

\section{Conclusion}
\label{sec:conclusion}

In this work, we present OmniRSeg, an omni referring expression segmentation model for Earth observation that supports all seven non-empty combinations of text, audio, and visual prompts. A common condition-token interface supports shared feature extraction and mask prediction. OmniRSeg-70K extends image--text--mask annotations with synthesized speech and category-matched visual references for learning and evaluation across prompt combinations. Evaluations demonstrate state-of-the-art segmentation performance among evaluated modality-specific methods and substantial gains over evaluated multimodal fusion baselines, alongside applicability to grounding, classification, and counting. It provides a practical foundation for geospatial perception that accommodates diverse referring inputs and outputs at multiple granularities.

{
    \small
    \bibliographystyle{ieeenat_fullname}
    \bibliography{main}

@String(CVPR= {IEEE Conf. Comput. Vis. Pattern Recog.})

@String(ICCV= {Int. Conf. Comput. Vis.})

@String(ECCV= {Eur. Conf. Comput. Vis.})

@String(AAAI = {AAAI})

@String(CVPR  = {CVPR})

@String(ICCV  = {ICCV})

@String(ECCV  = {ECCV})

@inproceedings{liu2024rmsin,
  title={Rotated multi-scale interaction network for referring remote sensing image segmentation},
  author={Liu, Sihan and Ma, Yiwei and Zhang, Xiaoqing and Wang, Haowei and Ji, Jiayi and Sun, Xiaoshuai and Ji, Rongrong},
  booktitle={2024 IEEE/CVF Conference on Computer Vision and Pattern Recognition (CVPR)},
  pages={26648--26658},
  year={2024},
  organization={IEEE}
}

@article{dong2024risbench,
  title={Cross-modal bidirectional interaction model for referring remote sensing image segmentation},
  author={Dong, Zhe and Sun, Yuzhe and Liu, Tianzhu and Zuo, Wangmeng and Gu, Yanfeng},
  journal={arXiv preprint arXiv:2410.08613},
  year={2024}
}

@article{hu2026qwen3-tts,
  title={Qwen3-tts technical report},
  author={Hu, Hangrui and Zhu, Xinfa and He, Ting and Guo, Dake and Zhang, Bin and Wang, Xiong and Guo, Zhifang and Jiang, Ziyue and Hao, Hongkun and Guo, Zishan and others},
  journal={arXiv preprint arXiv:2601.15621},
  year={2026}
}

@inproceedings{diwan2025paraspeechcaps,
  title={Scaling rich style-prompted text-to-speech datasets},
  author={Diwan, Anuj and Zheng, Zhisheng and Harwath, David and Choi, Eunsol},
  booktitle={Proceedings of the 2025 Conference on Empirical Methods in Natural Language Processing},
  pages={3639--3659},
  year={2025}
}

@article{fonseca2021fsd50k,
  title={Fsd50k: an open dataset of human-labeled sound events},
  author={Fonseca, Eduardo and Favory, Xavier and Pons, Jordi and Font, Frederic and Serra, Xavier},
  journal={IEEE/ACM Transactions on Audio, Speech, and Language Processing},
  volume={30},
  pages={829--852},
  year={2021},
  publisher={IEEE}
}

@inproceedings{yao2025remotesam,
  title={Remotesam: Towards segment anything for earth observation},
  author={Yao, Liang and Liu, Fan and Chen, Delong and Zhang, Chuanyi and Wang, Yijun and Chen, Ziyun and Xu, Wei and Di, Shimin and Zheng, Yuhui},
  booktitle={Proceedings of the 33rd ACM international conference on multimedia},
  pages={3027--3036},
  year={2025}
}

@article{hsu2021hubert,
  title={Hubert: Self-supervised speech representation learning by masked prediction of hidden units},
  author={Hsu, Wei-Ning and Bolte, Benjamin and Tsai, Yao-Hung Hubert and Lakhotia, Kushal and Salakhutdinov, Ruslan and Mohamed, Abdelrahman},
  journal={IEEE/ACM transactions on audio, speech, and language processing},
  volume={29},
  pages={3451--3460},
  year={2021},
  publisher={IEEE}
}

@article{zhu2026eupe,
  title={Efficient Universal Perception Encoder},
  author={Zhu, Chenchen and Suri, Saksham and Jose, Cijo and Oquab, Maxime and Szafraniec, Marc and Wen, Wei and Xiong, Yunyang and Labatut, Patrick and Bojanowski, Piotr and Krishnamoorthi, Raghuraman and others},
  journal={arXiv preprint arXiv:2603.22387},
  year={2026}
}

@inproceedings{zhang2024mgte,
  title={mGTE: Generalized Long-Context Text Representation and Reranking Models for Multilingual Text Retrieval},
  author={Zhang, Xin and Zhang, Yanzhao and Long, Dingkun and Xie, Wen and Dai, Ziqi and Tang, Jialong and Lin, Huan and Yang, Baosong and Xie, Pengjun and Huang, Fei and others},
  booktitle={Proceedings of the 2024 Conference on Empirical Methods in Natural Language Processing: Industry Track},
  pages={1393--1412},
  year={2024}
}

@article{li2023towards,
  title={Towards general text embeddings with multi-stage contrastive learning},
  author={Li, Zehan and Zhang, Xin and Zhang, Yanzhao and Long, Dingkun and Xie, Pengjun and Zhang, Meishan},
  journal={arXiv preprint arXiv:2308.03281},
  year={2023}
}

@inproceedings{wei2025dgl,
  title={Boosting multimodal learning via disentangled gradient learning},
  author={Wei, Shicai and Luo, Chunbo and Luo, Yang},
  booktitle={2025 IEEE/CVF International Conference on Computer Vision (ICCV)},
  pages={1--10},
  year={2025},
  organization={IEEE}
}

@inproceedings{rong2026rs2sam2,
  title={RS2-SAM2: Customized SAM2 for referring remote sensing image segmentation},
  author={Rong, Fu and Lan, Meng and Zhang, Qian and Zhang, Lefei},
  booktitle={Proceedings of the AAAI Conference on Artificial Intelligence},
  volume={40},
  number={11},
  pages={8751--8759},
  year={2026}
}

@article{chen2025rsrefseg2,
  title={Rsrefseg 2: Decoupling referring remote sensing image segmentation with foundation models},
  author={Chen, Keyan and Liu, Chenyang and Chen, Bowen and Zhang, Jiafan and Zou, Zhengxia and Shi, Zhenwei},
  journal={IEEE Transactions on Geoscience and Remote Sensing},
  volume={64},
  pages={1--20},
  year={2025},
  publisher={IEEE}
}

@article{yang2025lavttpami,
  title={Language-aware vision transformer for referring segmentation},
  author={Yang, Zhao and Wang, Jiaqi and Ye, Xubing and Tang, Yansong and Chen, Kai and Zhao, Hengshuang and Torr, Philip HS},
  journal={IEEE Transactions on Pattern Analysis and Machine Intelligence},
  volume={47},
  number={7},
  pages={5238--5255},
  year={2024},
  publisher={IEEE}
}

@inproceedings{wang2022cris,
  title={Cris: Clip-driven referring image segmentation},
  author={Wang, Zhaoqing and Lu, Yu and Li, Qiang and Tao, Xunqiang and Guo, Yandong and Gong, Mingming and Liu, Tongliang},
  booktitle={2022 IEEE/CVF Conference on Computer Vision and Pattern Recognition (CVPR)},
  pages={11676--11685},
  year={2022},
  organization={IEEE}
}

@article{wang2023seggpt,
  title={Seggpt: Segmenting everything in context},
  author={Wang, Xinlong and Zhang, Xiaosong and Cao, Yue and Wang, Wen and Shen, Chunhua and Huang, Tiejun},
  journal={arXiv preprint arXiv:2304.03284},
  year={2023}
}

@article{liu2024sine,
  title={A simple image segmentation framework via in-context examples},
  author={Liu, Yang and Jing, Chenchen and Li, Hengtao and Zhu, Muzhi and Chen, Hao and Wang, Xinlong and Shen, Chunhua},
  journal={Advances in Neural Information Processing Systems},
  volume={37},
  pages={25095--25119},
  year={2024}
}

@article{liu2023matcher,
  title={Matcher: Segment anything with one shot using all-purpose feature matching},
  author={Liu, Yang and Zhu, Muzhi and Li, Hengtao and Chen, Hao and Wang, Xinlong and Shen, Chunhua},
  journal={arXiv preprint arXiv:2305.13310},
  year={2023}
}

@InProceedings{cuttano2026insid3,
    author    = {Cuttano, Claudia and Trivigno, Gabriele and Reich, Christoph and Cremers, Daniel and Masone, Carlo and Roth, Stefan},
    title     = {INSID3: Training-Free In-Context Segmentation with DINOv3},
    booktitle = {Proceedings of the IEEE/CVF Conference on Computer Vision and Pattern Recognition (CVPR)},
    month     = {June},
    year      = {2026},
    pages     = {21638-21648}
}

@inproceedings{shen2025cotalk,
  title={CHAIN-OF-TALKERS (COTALK): Fast Human Annotation of Dense Image Captions},
  author={Shen, Yijun and Chen, Delong and Liu, Fan and Wang, Xingyu and Zhang, Chuanyi and Yao, Liang and Zheng, Yuhui},
  booktitle={Proceedings of the 2025 Conference on Empirical Methods in Natural Language Processing},
  pages={4444--4464},
  year={2025}
}

@article{li2026aeroreformer2,
title = {AeroReformer2: Spoken-query referring segmentation for aerial images},
journal = {ISPRS Journal of Photogrammetry and Remote Sensing},
volume = {243},
pages = {430-445},
year = {2027},
issn = {0924-2716},
doi = {https://doi.org/10.1016/j.isprsjprs.2026.10.009},
url = {https://www.sciencedirect.com/science/article/pii/S0924271626005101},
author = {Rui Li and Chenxi Duan and Haoyang Yang},
}

@inproceedings{luddecke2022clipseg,
  title={Image segmentation using text and image prompts},
  author={L{\"u}ddecke, Timo and Ecker, Alexander},
  booktitle={2022 IEEE/CVF Conference on Computer Vision and Pattern Recognition (CVPR)},
  pages={7076--7086},
  year={2022},
  organization={IEEE}
}

@article{zou2023seem,
  title={Segment everything everywhere all at once},
  author={Zou, Xueyan and Yang, Jianwei and Zhang, Hao and Li, Feng and Li, Linjie and Wang, Jianfeng and Wang, Lijuan and Gao, Jianfeng and Lee, Yong Jae},
  journal={Advances in neural information processing systems},
  volume={36},
  pages={19769--19782},
  year={2023}
}

@inproceedings{he2024anyref,
  title={Multi-modal instruction tuned llms with fine-grained visual perception},
  author={He, Junwen and Wang, Yifan and Wang, Lijun and Lu, Huchuan and He, Jun-Yan and Lan, Jin-Peng and Luo, Bin and Xie, Xuansong},
  booktitle={2024 IEEE/CVF Conference on Computer Vision and Pattern Recognition (CVPR)},
  pages={13980--13990},
  year={2024},
  organization={IEEE}
}

@inproceedings{carion2025sam3,
  title={Sam 3: Segment anything with concepts},
  author={Carion, Nicolas and Gustafson, Laura and Hu, Yuan-Ting and Debnath, Shoubhik and Hu, Ronghang and Suris Coll-Vinent, Didac and Ryali, Chaitanya and Alwala, Kalyan Vasudev and Khedr, Haitham and Huang, Andrew and others},
  booktitle={International conference on learning representations},
  volume={2026},
  pages={138846--138923},
  year={2026}
}

@article{zheng2025omni,
  title={Omni-Referring Image Segmentation},
  author={Zheng, Qiancheng and Shen, Yunhang and Luo, Gen and Song, Baiyang and Sun, Xing and Sun, Xiaoshuai and Zhou, Yiyi and Ji, Rongrong},
  journal={arXiv preprint arXiv:2512.06862},
  year={2025}
}

@article{gao2026dicor,
  title={DiCoR: Decoupled Referent Disambiguation and Contour Recalibration for Efficient Referring Remote Sensing Image Segmentation},
  author={Gao, Ziyang and Jiang, Zhizhuo and Chang, Jingjing and Yang, Yixin and Pan, Yuwen and Mao, Yong-Qiang and Liu, Yu and Chen, Hai-Bao},
  journal={arXiv preprint arXiv:2608.12980},
  year={2026}
}

@article{yuan2024rrsis,
  title={Rrsis: Referring remote sensing image segmentation},
  author={Yuan, Zhenghang and Mou, Lichao and Hua, Yuansheng and Zhu, Xiao Xiang},
  journal={IEEE Transactions on Geoscience and Remote Sensing},
  volume={62},
  pages={1--12},
  year={2024},
  publisher={IEEE}
}

@inproceedings{dlsa,
    title = "{DLSA}: Dual-Level Semantic Alignment with Adaptive Multi-Scale Modeling for Referring Remote {S}ensing Image Segmentation",
    author = "Qu, Wei  and Wei, Wei  and Zou, Shihao  and Cao, Zian",
    editor = "Lee, Hung-Yi  and Dev, Sunipa  and Li, Jessy  and Elliott, Desmond",
    booktitle = "Findings of the {A}ssociation for {C}omputational {L}inguistics: {EMNLP} 2026",
    month = oct,
    year = "2026",
    address = "Budapest, Hungary",
    publisher = "Association for Computational Linguistics",
    url = "https://aclanthology.org/2026.findings-emnlp.1026/",
    pages = "21687--21704",
    ISBN = "979-8-89176-462-0"
}

@InProceedings{radford2023whisper,
  title = 	 {Robust Speech Recognition via Large-Scale Weak Supervision},
  author =       {Radford, Alec and Kim, Jong Wook and Xu, Tao and Brockman, Greg and Mcleavey, Christine and Sutskever, Ilya},
  booktitle = 	 {Proceedings of the 40th International Conference on Machine Learning},
  pages = 	 {28492--28518},
  year = 	 {2023},
  editor = 	 {Krause, Andreas and Brunskill, Emma and Cho, Kyunghyun and Engelhardt, Barbara and Sabato, Sivan and Scarlett, Jonathan},
  volume = 	 {202},
  series = 	 {Proceedings of Machine Learning Research},
  month = 	 {23--29 Jul},
  publisher =    {PMLR},
  url = 	 {https://proceedings.mlr.press/v202/radford23a.html}
}

@article{liu2024remoteclip,
  title={Remoteclip: A vision language foundation model for remote sensing},
  author={Liu, Fan and Chen, Delong and Guan, Zhangqingyun and Zhou, Xiaocong and Zhu, Jiale and Ye, Qiaolin and Fu, Liyong and Zhou, Jun},
  journal={IEEE Transactions on Geoscience and Remote Sensing},
  volume={62},
  pages={1--16},
  year={2024},
  publisher={IEEE}
}

@InProceedings{yang2024remamber,
author="Yang, Yuhuan
and Ma, Chaofan
and Yao, Jiangchao
and Zhong, Zhun
and Zhang, Ya
and Wang, Yanfeng",
editor="Leonardis, Ale{\v{s}}
and Ricci, Elisa
and Roth, Stefan
and Russakovsky, Olga
and Sattler, Torsten
and Varol, G{\"u}l",
title="ReMamber: Referring Image Segmentation with Mamba Twister",
booktitle="Computer Vision -- ECCV 2024",
year="2025",
publisher="Springer Nature Switzerland",
address="Cham",
pages="108--126",
isbn="978-3-031-72684-2"
}

@article{zhang2024evfsam,
title = {EVF-SAM: Early Vision-Language Fusion for text-prompted Segment Anything Model},
journal = {Image and Vision Computing},
volume = {173},
pages = {106028},
year = {2026},
issn = {0262-8856},
doi = {https://doi.org/10.1016/j.imavis.2026.106028},
url = {https://www.sciencedirect.com/science/article/pii/S0262885626001356},
author = {Yuxuan Zhang and Tianheng Cheng and Lianghui Zhu and Lei Liu and Heng Liu and Longjin Ran and Xiaoxin Chen and Wenyu Liu and Xinggang Wang}
}

@inproceedings{lai2024lisa,
  title={Lisa: Reasoning segmentation via large language model},
  author={Lai, Xin and Tian, Zhuotao and Chen, Yukang and Li, Yanwei and Yuan, Yuhui and Liu, Shu and Jia, Jiaya},
  booktitle={2024 IEEE/CVF Conference on Computer Vision and Pattern Recognition (CVPR)},
  pages={9579--9589},
  year={2024},
  organization={IEEE}
}

@INPROCEEDINGS{ren2024pixellm,
  author={Ren, Zhongwei and Huang, Zhicheng and Wei, Yunchao and Zhao, Yao and Fu, Dongmei and Feng, Jiashi and Jin, Xiaojie},
  booktitle={2024 IEEE/CVF Conference on Computer Vision and Pattern Recognition (CVPR)}, 
  title={PixelLM: Pixel Reasoning with Large Multimodal Model}, 
  year={2024},
  volume={},
  number={},
  pages={26364-26373},
  doi={10.1109/CVPR52733.2024.02491}}

@inproceedings{zhang2024persam,
 author = {Zhang, Renrui and Jiang, Zhengkai and Guo, Ziyu and Yan, Shilin and Pan, Junting and Dong, Hao and Qiao, Yu and Peng, Gao and Li, Hongsheng},
 booktitle = {International Conference on Learning Representations},
 editor = {B. Kim and Y. Yue and S. Chaudhuri and K. Fragkiadaki and M. Khan and Y. Sun},
 pages = {18250--18279},
 title = {Personalize Segment Anything Model with One Shot},
 url = {https://proceedings.iclr.cc/paper_files/paper/2024/file/4f44e5c82dc7b0ba4472083e5dedb08e-Paper-Conference.pdf},
 volume = {2024},
 year = {2024}
}

@InProceedings{meng2024segic,
author="Meng, Lingchen
and Lan, Shiyi
and Li, Hengduo
and Alvarez, Jose M.
and Wu, Zuxuan
and Jiang, Yu-Gang",
editor="Leonardis, Ale{\v{s}}
and Ricci, Elisa
and Roth, Stefan
and Russakovsky, Olga
and Sattler, Torsten
and Varol, G{\"u}l",
title="SegIC: Unleashing the Emergent Correspondence for In-Context Segmentation",
booktitle="Computer Vision -- ECCV 2024",
year="2025",
publisher="Springer Nature Switzerland",
address="Cham",
pages="203--220",
isbn="978-3-031-72920-1"
}

@INPROCEEDINGS{sun2024vrpsam,
  author={Sun, Yanpeng and Chen, Jiahui and Zhang, Shan and Zhang, Xinyu and Chen, Qiang and Zhang, Gang and Ding, Errui and Wang, Jingdong and Li, Zechao},
  booktitle={2024 IEEE/CVF Conference on Computer Vision and Pattern Recognition (CVPR)}, 
  title={VRP-SAM: SAM with Visual Reference Prompt}, 
  year={2024},
  volume={},
  number={},
  pages={23565-23574},
  doi={10.1109/CVPR52733.2024.02224}}

@INPROCEEDINGS{sheng2025uniclsam,
  author={Sheng, Dianmo and Chen, Dongdong and Tan, Zhentao and Liu, Qiankun and Chu, Qi and Gong, Tao and Liu, Bin and Han, Jing and Tu, Wenbin and Xu, Shengwei and Yu, Nenghai},
  booktitle={2025 IEEE/CVF Conference on Computer Vision and Pattern Recognition (CVPR)}, 
  title={UNICL-SAM: Uncertainty-Driven In-Context Segmentation with Part Prototype Discovery}, 
  year={2025},
  volume={},
  number={},
  pages={20201-20211},
  doi={10.1109/CVPR52734.2025.01881}}

@inproceedings{wu2026skysensevita,
  title={SkySense-VITA: Towards Universal In-context Segmentation of Multi-modal Remote Sensing Imagery},
  author={Wu, Kang and Yu, Lei and Luo, Junwei and Dang, Bo and Zhang, Junjian and Cai, Xiangyuan and Hu, Hongwei and Chen, Jingdong and Li, Yansheng},
  booktitle={Proceedings of the IEEE/CVF Conference on Computer Vision and Pattern Recognition},
  pages={20553--20563},
  year={2026}
}

@inproceedings{ni2026unigeoseg,
  title={Unigeoseg: Towards unified open-world segmentation for geospatial scenes},
  author={Ni, Shuo and Wang, Di and Chen, He and Guo, Haonan and Zhang, Ning and Zhang, Jing},
  booktitle={Proceedings of the IEEE/CVF Conference on Computer Vision and Pattern Recognition},
  pages={34865--34876},
  year={2026}
}

@InProceedings{zhang2024psalm,
    author="Zhang, Zheng
    and Ma, Yeyao
    and Zhang, Enming
    and Bai, Xiang",
    editor="Leonardis, Ale{\v{s}}
    and Ricci, Elisa
    and Roth, Stefan
    and Russakovsky, Olga
    and Sattler, Torsten
    and Varol, G{\"u}l",
    title="PSALM: Pixelwise SegmentAtion with Large Multi-modal Model",
    booktitle="Computer Vision -- ECCV 2024",
    year="2025",
    publisher="Springer Nature Switzerland",
    address="Cham",
    pages="74--91",
    isbn="978-3-031-72754-2"
}

@INPROCEEDINGS{rasheed2024glamm,
  author={Rasheed, Hanoona and Maaz, Muhammad and Shaji, Sahal and Shaker, Abdelrahman and Khan, Salman and Cholakkal, Hisham and Anwer, Rao M. and Xing, Eric and Yang, Ming-Hsuan and Khan, Fahad S.},
  booktitle={2024 IEEE/CVF Conference on Computer Vision and Pattern Recognition (CVPR)}, 
  title={GLaMM: Pixel Grounding Large Multimodal Model}, 
  year={2024},
  volume={},
  number={},
  pages={13009-13018},
  doi={10.1109/CVPR52733.2024.01236}}

@INPROCEEDINGS{liu2025cosine,
  author={Liu, Yang and Yin, Yufei and Jing, Chenchen and Zhu, Muzhi and Chen, Hao and Xi, Yuling and Feng, Bo and Wang, Hao and Li, Shiyu and Shen, Chunhua},
  booktitle={2025 IEEE/CVF International Conference on Computer Vision (ICCV)}, 
  title={Unified Open-World Segmentation with Multi-Modal Prompts}, 
  year={2025},
  volume={},
  number={},
  pages={21557-21567},
  doi={10.1109/ICCV51701.2025.02002}}

@article{zhang2026htvg,
  title={Hierarchical textual-visual guidance for referring remote sensing segmentation},
  author={Zhang, Shiyu and Zhou, Qing and Wang, Qi and Yuan, Yuan and Gao, Junyu},
  journal={Pattern Recognition},
  pages={113579},
  year={2026},
  publisher={Elsevier}
}

@article{shabbir2025geopixel,
  title={Geopixel: Pixel grounding large multimodal model in remote sensing},
  author={Shabbir, Akashah and Zumri, Mohammed and Bennamoun, Mohammed and Khan, Fahad S and Khan, Salman},
  journal={arXiv preprint arXiv:2501.13925},
  year={2025}
}

@inproceedings{xin2026segearthr2,
  title={Segearth-r2: Towards comprehensive language-guided segmentation for remote sensing images},
  author={Xin, Zepeng and Li, Kaiyu and Chen, Luodi and Li, Wanchen and Yuchen, Xiao and Qiao, Hui and Zhang, Weizhan and Meng, Deyu and Cao, Xiangyong},
  booktitle={Proceedings of the IEEE/CVF Conference on Computer Vision and Pattern Recognition},
  pages={13199--13210},
  year={2026}
}

@article{taourirte2026unirsseg,
  title={UniRS-Seg: Shared Sparse--Dense Query Decoding for Joint Semantic and Referring Remote Sensing Segmentation},
  author={Taourirte, Aya and Huan, Hai},
  journal={Remote Sensing},
  volume={18},
  number={21},
  pages={3658},
  year={2026},
  publisher={MDPI}
}

@article{hu2024minicpm,
  title={Minicpm: Unveiling the potential of small language models with scalable training strategies},
  author={Hu, Shengding and Tu, Yuge and Han, Xu and He, Chaoqun and Cui, Ganqu and Long, Xiang and Zheng, Zhi and Fang, Yewei and Huang, Yuxiang and Zhao, Weilin and others},
  journal={arXiv preprint arXiv:2404.06395},
  year={2024}
}

@article{chen2023minigptv2,
  title={Minigpt-v2: large language model as a unified interface for vision-language multi-task learning},
  author={Chen, Jun and Zhu, Deyao and Shen, Xiaoqian and Li, Xiang and Liu, Zechun and Zhang, Pengchuan and Krishnamoorthi, Raghuraman and Chandra, Vikas and Xiong, Yunyang and Elhoseiny, Mohamed},
  journal={arXiv preprint arXiv:2310.09478},
  year={2023}
}

@article{bai2023qwenvlchat,
  title={Qwen technical report},
  author={Bai, Jinze and Bai, Shuai and Chu, Yunfei and Cui, Zeyu and Dang, Kai and Deng, Xiaodong and Fan, Yang and Ge, Wenbin and Han, Yu and Huang, Fei and others},
  journal={arXiv preprint arXiv:2309.16609},
  year={2023}
}

@article{lin2023sphinx,
  title={Sphinx: The joint mixing of weights, tasks, and visual embeddings for multi-modal large language models},
  author={Lin, Ziyi and Liu, Chris and Zhang, Renrui and Gao, Peng and Qiu, Longtian and Xiao, Han and Qiu, Han and Lin, Chen and Shao, Wenqi and Chen, Keqin and others},
  journal={arXiv preprint arXiv:2311.07575},
  year={2023}
}

@inproceedings{liu2024llava1.5,
  title={Improved baselines with visual instruction tuning},
  author={Liu, Haotian and Li, Chunyuan and Li, Yuheng and Lee, Yong Jae},
  booktitle={2024 IEEE/CVF Conference on Computer Vision and Pattern Recognition (CVPR)},
  pages={26286--26296},
  year={2024},
  organization={IEEE}
}

@inproceedings{kuckreja2024geochat,
  title={Geochat: Grounded large vision-language model for remote sensing},
  author={Kuckreja, Kartik and Danish, Muhammad Sohail and Naseer, Muzammal and Das, Abhijit and Khan, Salman and Khan, Fahad Shahbaz},
  booktitle={2024 IEEE/CVF Conference on Computer Vision and Pattern Recognition (CVPR)},
  pages={27831--27840},
  year={2024},
  organization={IEEE}
}

@inproceedings{muhtar2402lhrs,
  title={Lhrs-bot: Empowering remote sensing with vgi-enhanced large multimodal language model},
  author={Muhtar, Dilxat and Li, Zhenshi and Gu, Feng and Zhang, Xueliang and Xiao, Pengfeng},
  booktitle={European Conference on Computer Vision},
  pages={440--457},
  year={2024},
  organization={Springer}
}

@inproceedings{soni2025earthdial,
  title={Earthdial: Turning multi-sensory earth observations to interactive dialogues},
  author={Soni, Sagar and Dudhane, Akshay and Debary, Hiyam and Fiaz, Mustansar and Munir, Muhammad Akhtar and Danish, Muhammad Sohail and Fraccaro, Paolo and Watson, Campbell D and Klein, Levente J and Khan, Fahad Shahbaz and others},
  booktitle={2025 IEEE/CVF Conference on Computer Vision and Pattern Recognition (CVPR)},
  pages={14303--14313},
  year={2025},
  organization={IEEE}
}

@article{yao2025falcon,
  title={Falcon: A remote sensing vision-language foundation model (technical report)},
  author={Yao, Kelu and Xu, Nuo and Yang, Rong and Xu, Yingying and Gao, Zhuoyan and Kitrungrotsakul, Titinunt and Ren, Yi and Zhang, Pu and Wang, Jin and Wei, Ning and others},
  journal={arXiv preprint arXiv:2503.11070},
  year={2025}
}

@inproceedings{liu2026skymoe,
  title={SkyMoE: A vision-language foundation model for enhancing geospatial interpretation with mixture of experts},
  author={Liu, Jiaqi and Fu, Ronghao and Sun, Lang and Liu, Haoran and Yang, Xiao and Zhang, Weipeng and Na, Xu and Duan, Zhuoran and Yang, Bo},
  booktitle={Proceedings of the AAAI Conference on Artificial Intelligence},
  volume={40},
  number={9},
  pages={7168--7178},
  year={2026}
}
}

\clearpage
\setcounter{page}{1}
\maketitlesupplementary

\appendix
\renewcommand{\thesection}{\Alph{section}}
\renewcommand{\thesubsection}{\thesection.\arabic{subsection}}

We provide implementation details in Sec.~\ref{sec:supp_implementation}, additional ablations and speech transcription analysis in Sec.~\ref{sec:supp_experiments}, and qualitative results for individual-prompt segmentation and three downstream perception tasks in Sec.~\ref{sec:supp_qualitative}.

\section{Implementation Details}
\label{sec:supp_implementation}

\subsection{Network Architecture}
\label{sec:supp_architecture}

OmniRSeg uses EUPE-ConvNeXt-B for image encoding, GTE-ModernBERT-Base for text encoding, and HuBERT-Base for speech encoding. The target image and visual reference share the image backbone. Reference features are extracted without prompt conditioning, whereas target-image features are conditioned on the available prompt tokens. All prompt configurations use the same segmentation network.

\noindent\textbf{Condition Tokens.} Text features pass through layer normalization and a linear projection. Speech features pass through layer normalization and a two-layer projection with GELU activation. Both branches produce 768-dimensional condition tokens. Text inputs use a maximum token length of 50. Speech is converted to mono, resampled to 16 kHz, and processed as a temporal feature sequence. The configured input limit is 10 seconds, corresponding to at most 499 HuBERT feature tokens. Longer recordings are truncated, while shorter recordings are padded. Validity masks exclude padded positions from prompt conditioning.

The visual branch produces nine condition tokens. Mask-normalized $2{\times}2$ pooling at the second and third image stages yields eight local tokens, and global masked pooling at the final stage provides one object-level token. Stage-specific linear projections map them to the common feature dimension. Pooling regions with insufficient foreground support are marked invalid. Available token sequences and validity masks are concatenated, while unavailable modalities contribute no tokens.

\noindent\textbf{Mask Prediction.} Target images are resized to $896{\times}896$. The decoder progressively upsamples and concatenates the four backbone feature maps, using convolutional refinement with 512 intermediate channels. A final $1{\times}1$ convolution produces foreground and background logits. These are bilinearly upsampled to the input resolution, and the predicted mask is obtained by selecting the higher-scoring class at each pixel.

\subsection{Prompt Preparation}
\label{sec:supp_prompt_construction}

\noindent\textbf{Visual Reference Preprocessing.} We crop each reference image around its annotated object while retaining surrounding context. The reference mask determines a bounding box with width $w$ and height $h$. Before boundary adjustment, we construct an object-centered square with side length $\max(w,h,64)$ pixels and add a 20\% context margin on each side. The crop is adjusted to the image boundaries and applied identically to the reference image and mask.

The cropped image and mask are resized together, with nearest-neighbor interpolation for the mask. The mask is also resized to each selected feature resolution before pooling. This preserves the correspondence between the reference appearance and foreground support throughout token extraction. Reference preprocessing uses the reference annotation, not the target-image ground-truth mask.

\begin{figure*}[t]
    \centering
    \includegraphics[
        width=\textwidth,
        height=0.80\textheight,
        keepaspectratio
    ]{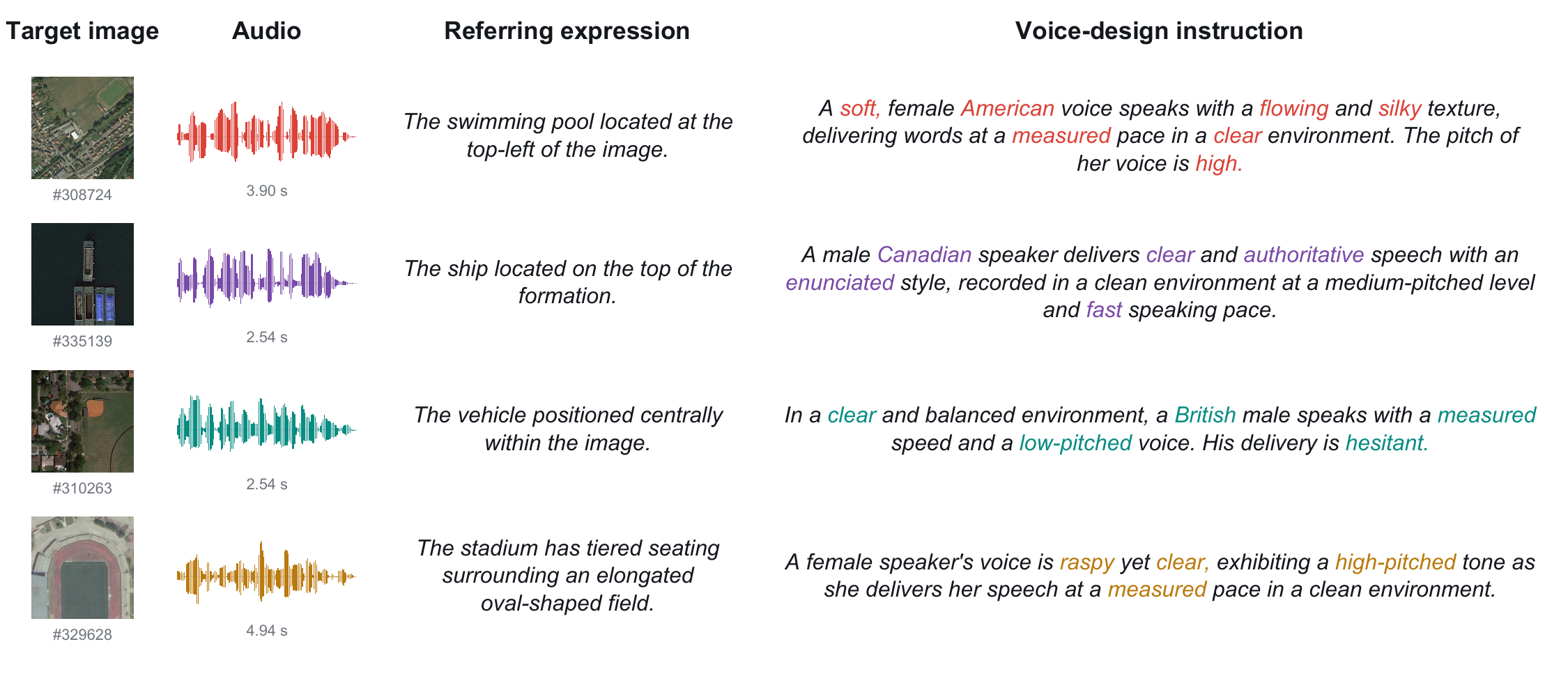}
    \caption{Examples of synthesized speech in OmniRSeg-70K. Each example shows the target image, audio waveform, original referring expression, and the voice-design instruction used for synthesis. Colored words highlight selected vocal characteristics and delivery cues.}
    \label{fig:supp_speech_prompt}
\end{figure*}

\noindent\textbf{Speech Synthesis and Quality Control.} We synthesize the original referring expressions using Qwen3-TTS VoiceDesign, with English as the synthesis language. Separately sampled instructions from ParaSpeechCaps control vocal characteristics and delivery, while the source expressions are supplied unchanged as the text to be spoken. Fig.~\ref{fig:supp_speech_prompt} shows synthesized utterances with their source expressions and voice-design instructions.

We automatically screen the recordings for decoding failures, empty files, prolonged silence, abrupt truncation, abnormal signal amplitudes, and atypical durations. To check whether the generated speech preserves the referring content, we additionally inspect 1,000 randomly sampled recordings by listening to each utterance alongside its source expression. The audit covers content completeness, semantic consistency, and intelligibility, with particular attention to omissions, repetitions, or substitutions involving target categories, spatial relations, and attributes such as size, color, and quantity. Recordings flagged by the automatic checks or manual audit are regenerated and rechecked using the same criteria. This process is repeated until the identified recording or content errors are resolved.

\subsection{Training Procedure}
\label{sec:supp_train_procedure}

We adopt disentangled gradient learning (DGL) to coordinate full-prompt and individual-prompt supervision. When DGL is enabled, each iteration contains an auxiliary pass and a full-prompt pass, followed by one optimizer step. The auxiliary modality cycles through text, speech, and visual references, using the same schedule across distributed workers.

\noindent\textbf{Auxiliary Backward Pass.} The active prompt tokens remain attached to the computation graph. The individual-prompt loss is backpropagated through the prediction network to the active prompt branch. Visual-only supervision uses eligible samples; when none are present, its loss contribution is zero.

\noindent\textbf{Discarding Auxiliary Gradients.} The auxiliary loss is first backpropagated through the prediction network. Before the full-prompt pass, its gradients for the interaction modules and mask decoder are cleared, while those for the active prompt branch and shared image backbone are retained.

\noindent\textbf{Full-Prompt Backward Pass.} The full-prompt pass detaches the encoded prompt tokens before target-image conditioning. Its loss therefore updates the shared prediction modules without propagating through the token interface into the prompt-specific encoders. The shared image backbone retains its auxiliary contribution and receives the full-prompt contribution through target-image encoding. The optimizer then applies the retained gradients in a single update. Auxiliary passes are used only during training.

To examine the resulting behavior, we compare the joint-training and DGL checkpoints on identical ordered diagnostic mini-batches using clean synthesized speech from the training partition. Model weights remain fixed. For the audio-specific parameters $\theta_A$, we compute the full-prompt and audio-only gradients:
\begin{equation}
    g_A^{o}=\nabla_{\theta_A}\mathcal{L}_{\mathrm{omni}},
    \qquad
    g_A^{a}=\nabla_{\theta_A}\mathcal{L}_{A}.
    \label{eq:supp_audio_gradients}
\end{equation}
Token detachment is temporarily disabled during the full-prompt probe for both checkpoints, exposing the gradient that DGL would otherwise block. For nonzero gradient norms, directional agreement is measured by
\begin{equation}
    c_A=
    \frac{\langle g_A^{o},g_A^{a}\rangle}
    {\|g_A^{o}\|_2\|g_A^{a}\|_2}.
    \label{eq:supp_gradient_cosine}
\end{equation}
The conflict rate is the fraction of diagnostic batches with $c_A<0$ among those with nonzero gradient norms. Local mean curves use normal-approximation 95\% confidence intervals, while local conflict rates use Wilson intervals. These intervals summarize batch-level variation at fixed checkpoints, rather than variation across independent training runs.

\begin{table}[t]
\caption{Ablation of auxiliary gradient scaling on Omni-RRSISD. Omni-test uses all three prompts ($T{+}A{+}V$). Best results are \textbf{bold}, and second-best results are \underline{underlined}.}
\label{tab:scaling}
\centering
\footnotesize
\setlength{\tabcolsep}{2pt}
\renewcommand{\arraystretch}{1.1}
\begin{tabularx}{\columnwidth}{c*{8}{>{\centering\arraybackslash}X}}
\toprule
\multirow{2}{*}{$\lambda$} & \multicolumn{2}{c}{Text-test} & \multicolumn{2}{c}{Visual-test} & \multicolumn{2}{c}{Audio-test} & \multicolumn{2}{c}{Omni-test} \\
\cmidrule(lr){2-3}\cmidrule(lr){4-5}\cmidrule(lr){6-7}\cmidrule(lr){8-9}
& \textit{mIoU} & \textit{oIoU} & \textit{mIoU} & \textit{oIoU} & \textit{mIoU} & \textit{oIoU} & \textit{mIoU} & \textit{oIoU} \\
\midrule
0.5 & \underline{63.57} & \underline{74.97} & \textbf{61.56} & \underline{71.69} & \underline{62.87} & \underline{75.11} & \underline{63.95} & \underline{75.37} \\
\rowcolor{blue!10}
1 & \textbf{65.21} & \textbf{76.63} & \underline{61.45} & \textbf{72.32} & \textbf{64.71} & \textbf{76.09} & \textbf{65.81} & \textbf{76.88} \\
2 & 60.57 & 72.72 & 58.15 & 66.55 & 0.04 & 0.00 & 61.02 & 73.15 \\
\bottomrule
\end{tabularx}
\end{table}

\begin{figure*}[t]
    \centering
    \includegraphics[
        width=\textwidth,
        height=0.80\textheight,
        keepaspectratio
    ]{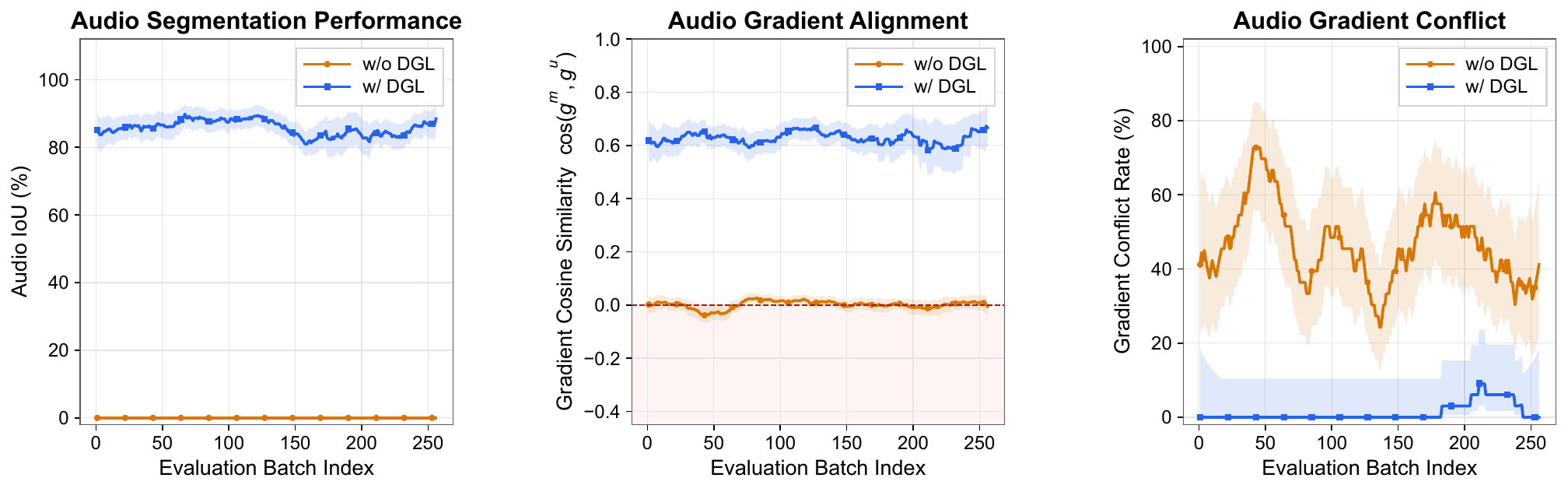}
    \caption{Audio-only prediction and gradient behavior at fixed checkpoints. The panels report locally averaged sample IoU, gradient cosine similarity, and conflict rate over identical ordered diagnostic batches. Shaded regions show approximate 95\% confidence intervals for local means and Wilson intervals for local conflict rates. The horizontal axis denotes diagnostic batch order rather than training iterations.}
    \label{fig:supp_gradient}
\end{figure*}

Fig.~\ref{fig:supp_gradient} shows near-zero audio-only IoU and weak gradient agreement for the joint-training checkpoint. The DGL checkpoint exhibits higher audio-only IoU, more positive alignment, and fewer conflicts over the inspected batches. These observations complement the training-strategy ablation. The horizontal axis represents diagnostic batch order at fixed checkpoints, rather than training progress.

\section{Ablation Studies}
\label{sec:supp_experiments}

\subsection{Auxiliary Gradient Scaling}
\label{sec:supp_scaling}

We vary the auxiliary gradient scaling coefficient $\lambda$ to examine the strength of individual-prompt supervision. As shown in Tab.~\ref{tab:scaling}, $\lambda=1$ achieves the highest text, audio, and full-prompt scores among the evaluated settings. Reducing it to 0.5 yields slightly higher visual mIoU, but lower scores in the other settings. Increasing it to 2 sharply degrades audio-only performance and also reduces full-prompt accuracy. These comparisons support unit scaling for the evaluated configuration.

\subsection{Visual Reference Preprocessing}
\label{sec:supp_visual_preprocessing}

\begin{figure*}[t]
    \centering
    \includegraphics[
        width=\textwidth,
        height=0.80\textheight,
        keepaspectratio
    ]{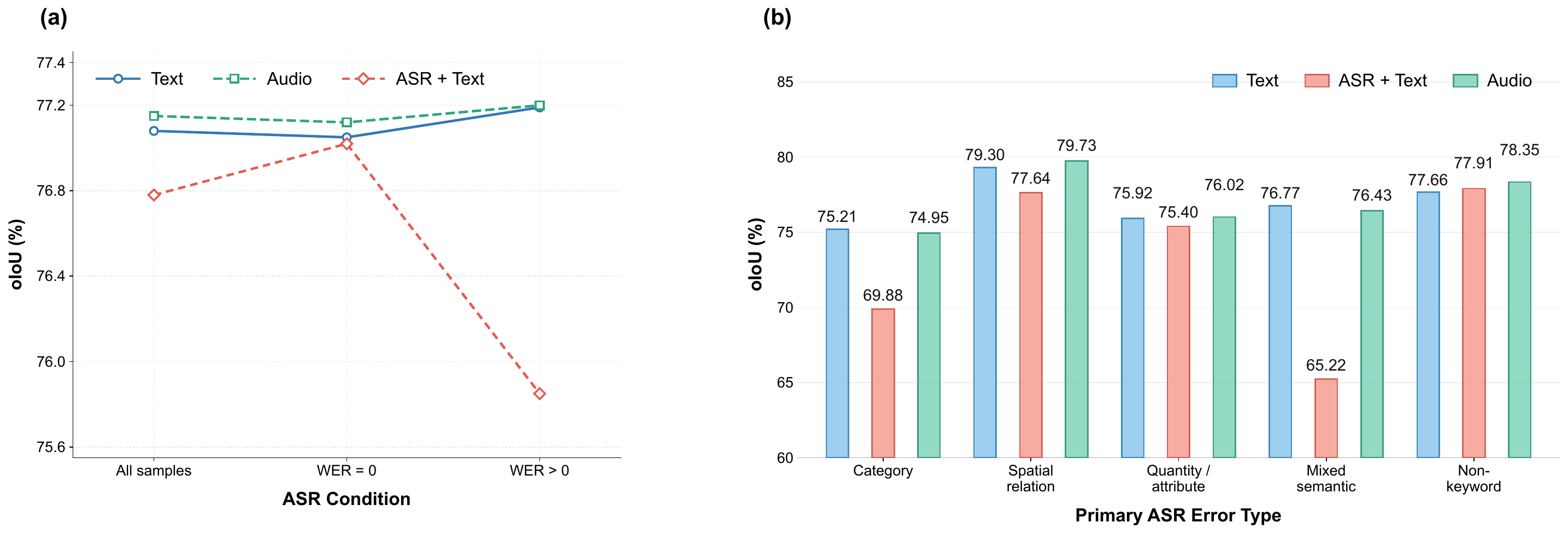}
    \caption{Segmentation performance with intermediate speech transcription. (a) oIoU on all samples and subsets defined by zero or nonzero WER. (b) oIoU for selected transcript-edit types. Text, ASR + Text, and Audio use the original expression, a Whisper-Base transcript, and direct speech input. Each group compares identical target samples.}
    \label{fig:supp_asr}
\end{figure*}

We compare encoding the complete reference image with object-centered cropping. Both variants use the reference object mask and are trained and evaluated with visual prompts alone on Omni-RRSISD. The comparison changes the reference preprocessing while retaining the same type of supervision.

Tab.~\ref{tab:supp_visual_crop} shows that cropping changes mIoU from 57.20\% to 57.22\%, while increasing oIoU from 68.33\% to 70.55\%. Cropping improves oIoU by 2.22 percentage points, while mIoU remains nearly unchanged in this visual-only setting.

\subsection{Speech Transcription Analysis}
\label{sec:supp_asr}

We compare direct speech encoding with an ASR-based pipeline to examine the effect of input processing on segmentation. Audio directly encodes the speech waveform, whereas ASR + Text transcribes the same utterance with Whisper-Base before text segmentation. Text uses the original referring expression as a reference. All three routes are evaluated on identical targets.

Fig.~\ref{fig:supp_asr}(a) separates utterances with zero and nonzero WER. On samples with nonzero WER, direct speech segmentation achieves 77.20\% oIoU, compared with 75.85\% for ASR + Text and 77.19\% for original text. Relative to original-text input, ASR-based segmentation reduces oIoU by 1.34 percentage points on this subset, while direct speech segmentation yields a similar score.

\begin{table}[t]
\caption{Ablation of visual reference preprocessing on Omni-RRSISD under visual-only training and evaluation. Both variants use the reference object mask. Best results are \textbf{bold}.}
\label{tab:supp_visual_crop}
\centering
\small
\setlength{\tabcolsep}{5pt}
\renewcommand{\arraystretch}{1.1}
\begin{tabularx}{\columnwidth}{Xcc}
\toprule
Reference preprocessing & \textit{mIoU} & \textit{oIoU} \\
\midrule
Full reference image & 57.20 & 68.33 \\
\rowcolor{blue!10}
Object-centered crop & \textbf{57.22} & \textbf{70.55} \\
\bottomrule
\end{tabularx}
\end{table}

For error classification, the original and transcribed expressions are converted to lowercase word sequences and aligned using minimum word-edit distance. Category, spatial, and quantity/attribute vocabularies identify target-related edits. Edits involving these keywords take precedence over accompanying function-word or filler changes, and edits involving multiple keyword groups form the mixed group. Recognized spelling and inflectional variants are distinguished from keyword changes.

Fig.~\ref{fig:supp_asr}(b) shows larger oIoU reductions for ASR + Text on category-keyword and mixed-keyword edits, while direct speech segmentation remains closer to the original-text results. These comparisons suggest that the impact of intermediate transcription varies with the affected parts of the referring expression.

\section{Qualitative Results}
\label{sec:supp_qualitative}

We provide additional visualizations for text-, visual-, and speech-prompted segmentation, followed by visual grounding, multi-label classification, and object counting. The segmentation examples examine each prompt modality independently. The downstream examples extend the visualization to task outputs obtained from segmentation predictions through postprocessing.

\subsection{Single-Prompt Segmentation}
\label{sec:supp_single_results}

\begin{figure*}[p]
    \centering
    \includegraphics[
        width=\textwidth,
        height=0.90\textheight,
        keepaspectratio
    ]{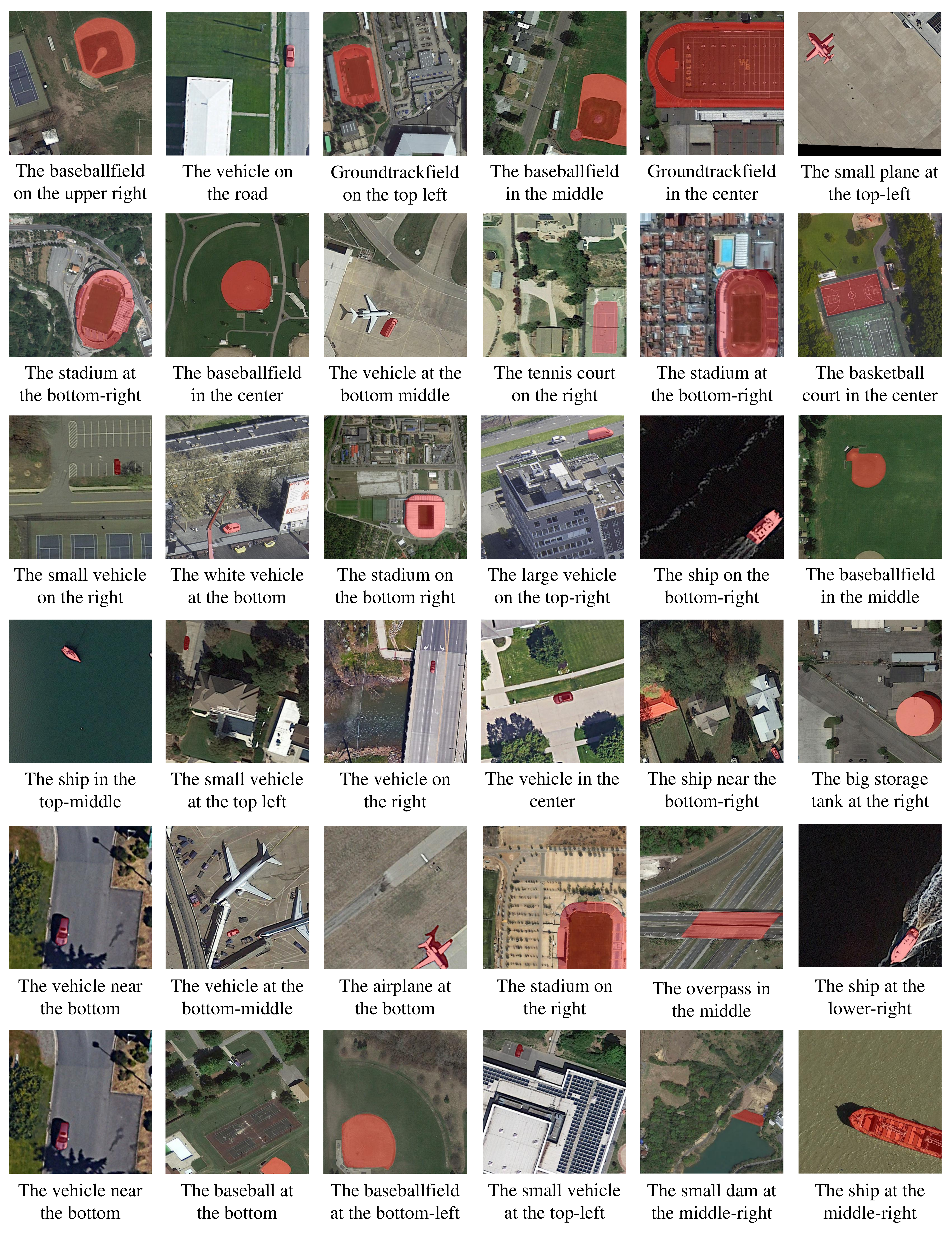}
    \caption{Qualitative results of text-prompted segmentation. Each example shows the referring expression, target image, predicted mask, and ground-truth annotation.}
    \label{fig:supp_text}
\end{figure*}

\noindent\textbf{Text-Prompted Segmentation.} Fig.~\ref{fig:supp_text} presents segmentation predictions conditioned on textual referring expressions. Each example pairs the expression with the target image, predicted mask, and ground-truth annotation.

\begin{figure*}[p]
    \centering
    \includegraphics[
        width=\textwidth,
        height=0.90\textheight,
        keepaspectratio
    ]{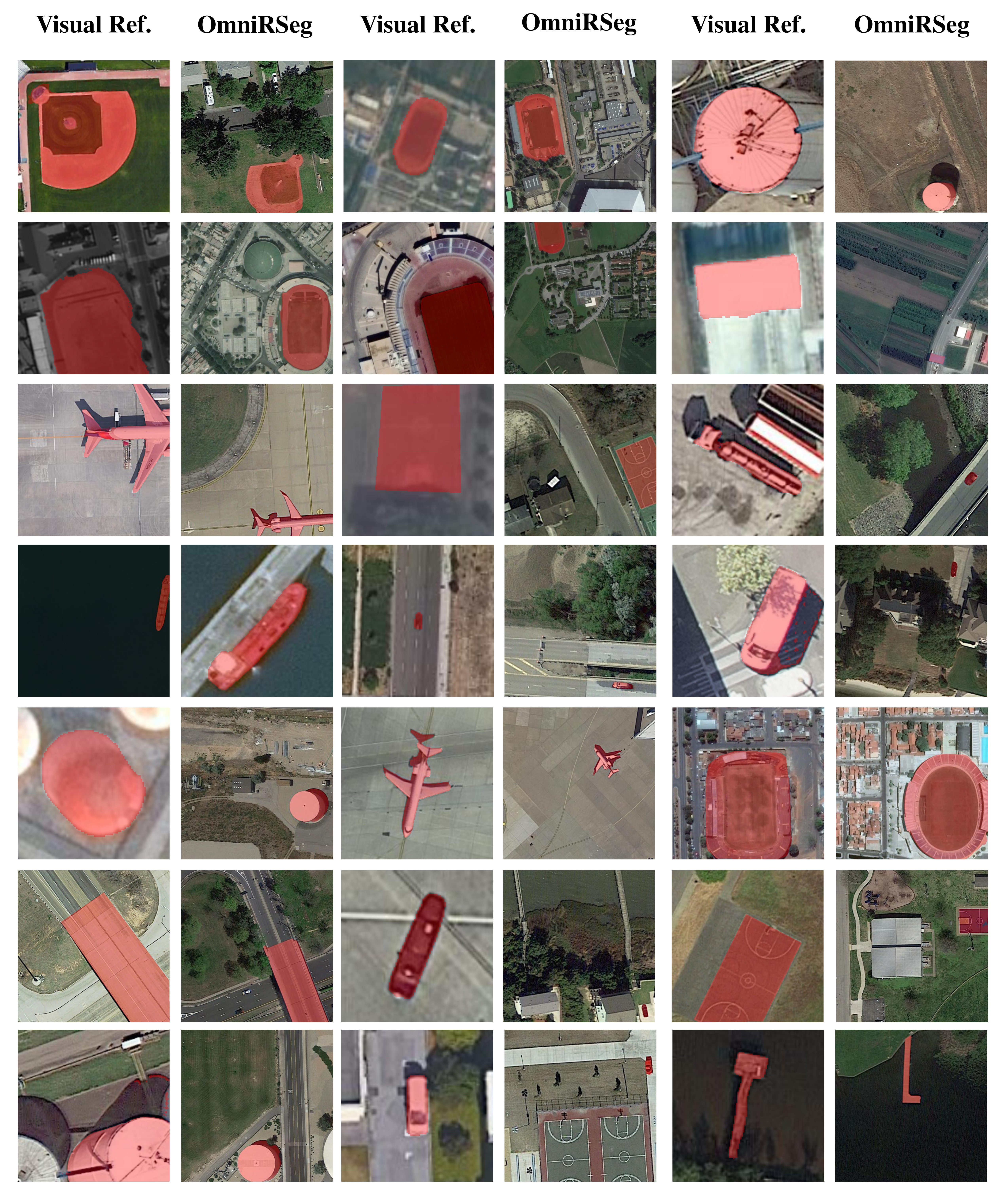}
    \caption{Qualitative results of visual-prompted segmentation. Each example includes a mask-annotated reference, target image, predicted mask, and ground-truth annotation.}
    \label{fig:supp_visual}
\end{figure*}

\noindent\textbf{Visual-Prompted Segmentation.} Fig.~\ref{fig:supp_visual} presents visual-only segmentation examples with the reference image and its object annotation. Predictions are shown alongside the target images and ground-truth masks. No textual expression or speech prompt is provided to the model in this setting.

\begin{figure*}[p]
    \centering
    \includegraphics[
        width=\textwidth,
        height=0.90\textheight,
        keepaspectratio
    ]{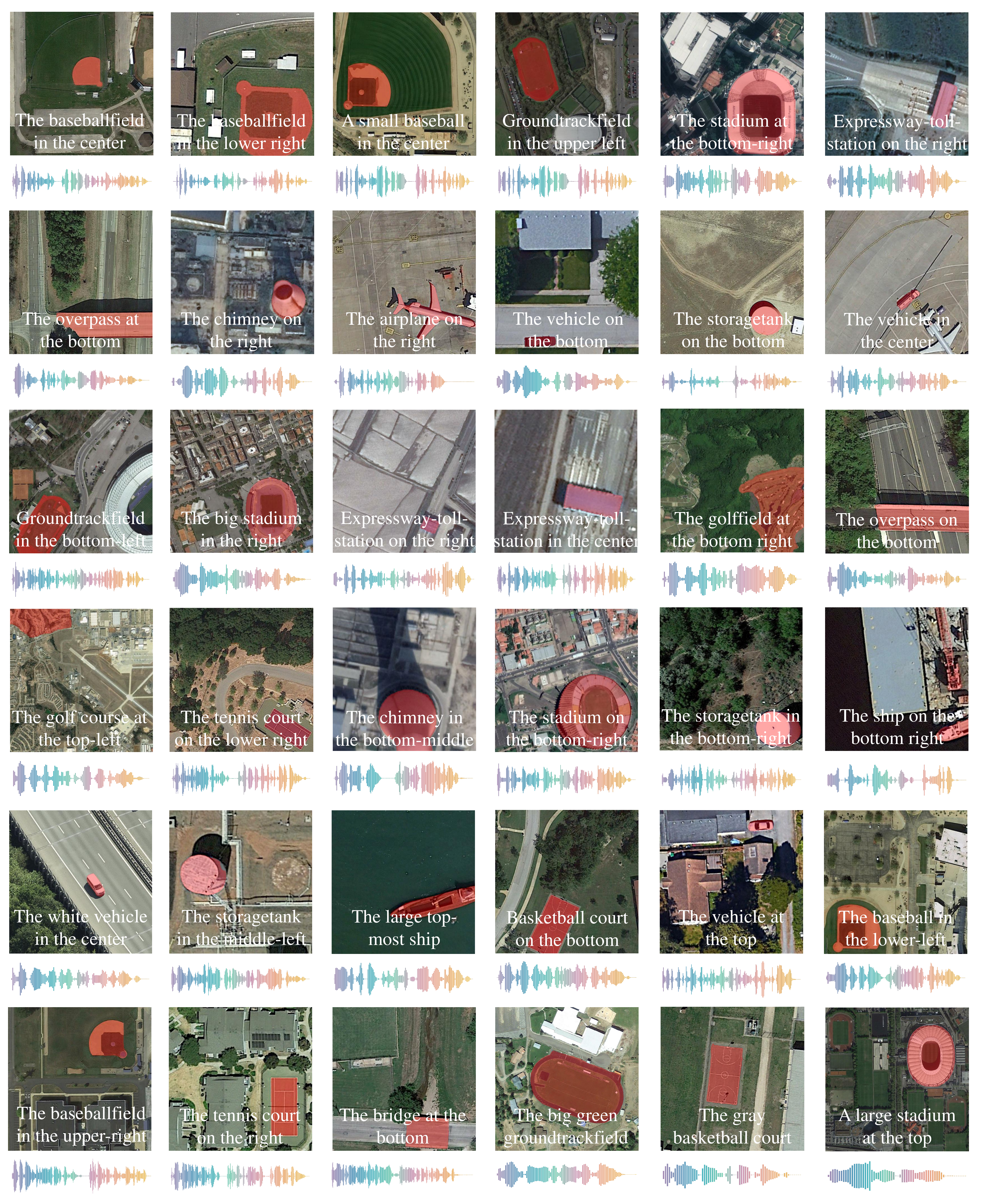}
    \caption{Qualitative results of speech-prompted segmentation. Source expressions are displayed for readability, while the model receives only the corresponding speech prompts. Predictions are shown with the target images and ground-truth masks.}
    \label{fig:supp_audio}
\end{figure*}

\noindent\textbf{Speech-Prompted Segmentation.} Fig.~\ref{fig:supp_audio} presents segmentation predictions from speech input. The source expressions are displayed for readability, but are not supplied as additional text prompts. The model directly encodes the corresponding waveforms to predict the referred regions.

\subsection{Downstream Perception Tasks}
\label{sec:supp_downstream}

\begin{figure*}[p]
    \centering
    \includegraphics[
        width=\textwidth,
        height=0.90\textheight,
        keepaspectratio
    ]{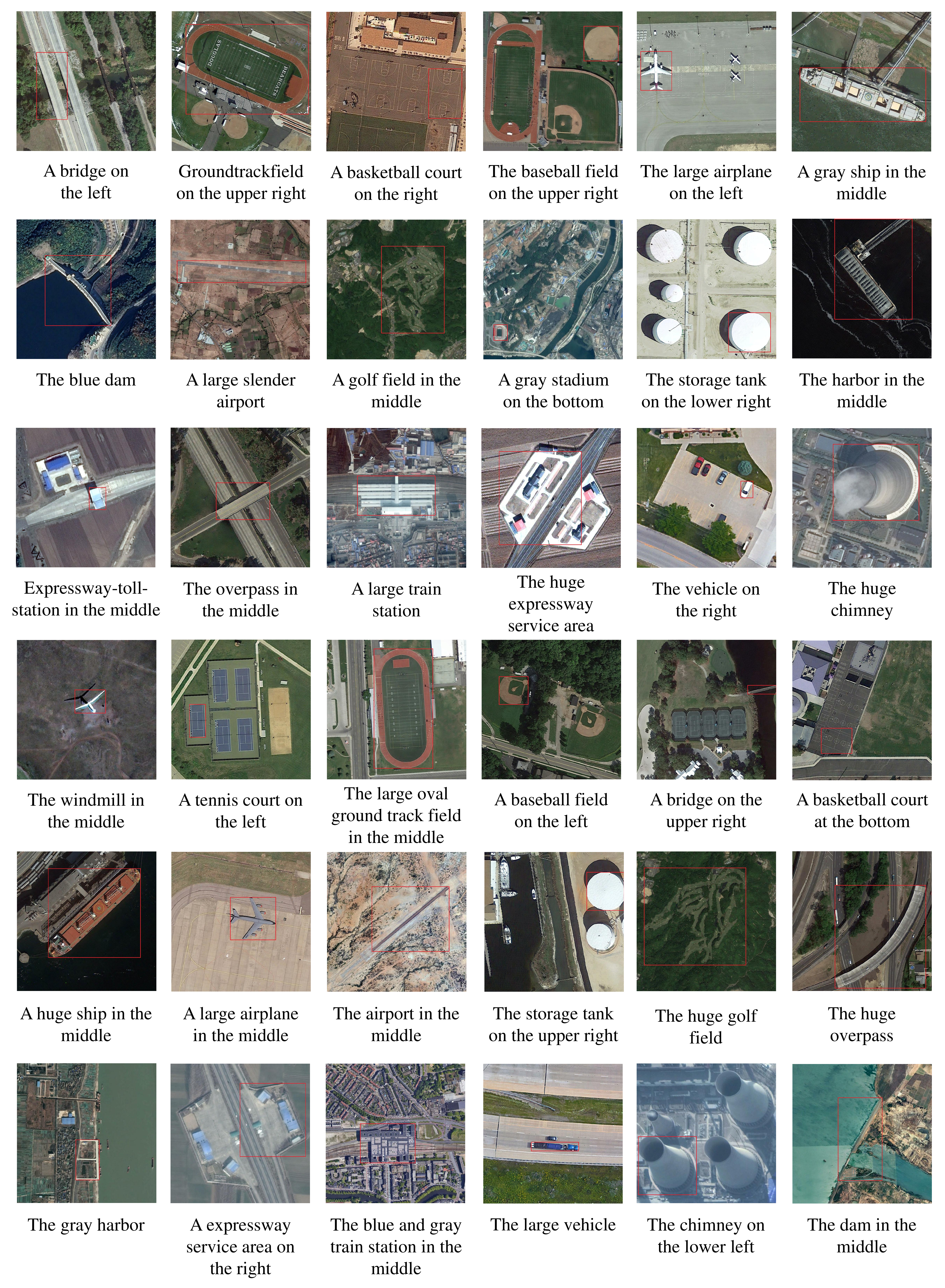}
    \caption{Qualitative results on visual grounding. Selected foreground components are converted into enclosing horizontal bounding boxes. Input prompts are shown with the corresponding target images and grounding outputs.}
    \label{fig:supp_grounding}
\end{figure*}

\noindent\textbf{Visual Grounding.} We derive grounding boxes from the foreground probability map. After thresholding, we select the connected component with the largest accumulated foreground confidence above the background level and convert it to an enclosing horizontal bounding box in the original image coordinates. Fig.~\ref{fig:supp_grounding} displays the input prompts and resulting boxes.

\begin{figure*}[p]
    \centering
    \includegraphics[
        width=\textwidth,
        height=0.90\textheight,
        keepaspectratio
    ]{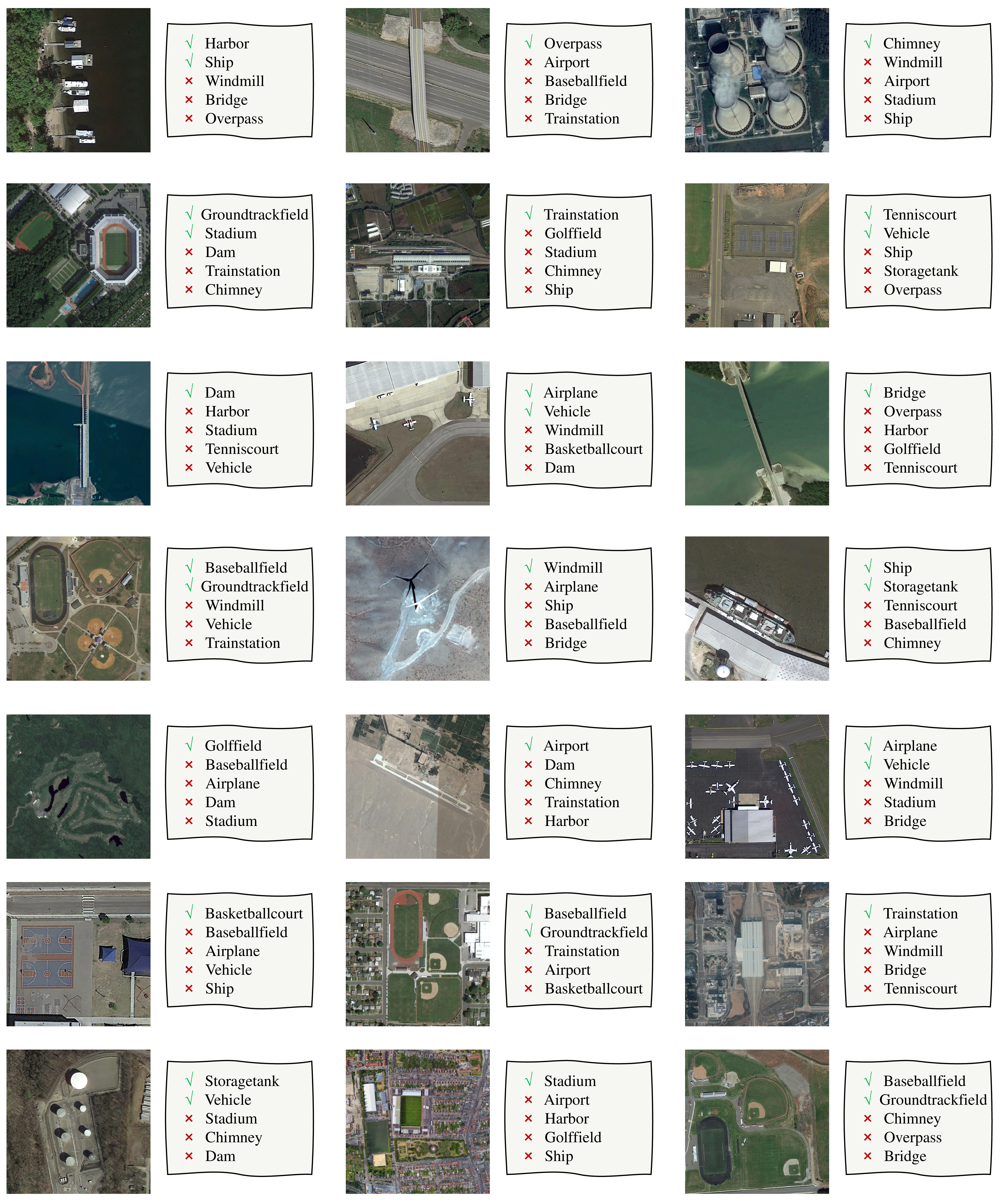}
    \caption{Qualitative results on multi-label classification. Category presence is determined from retained region candidates after confidence and area filtering and cross-class non-maximum suppression. Each example shows the target image and predicted category labels.}
    \label{fig:supp_multilabel}
\end{figure*}

\noindent\textbf{Multi-Label Classification.} We determine category presence from candidate boxes obtained through segmentation-based region extraction. Candidates undergo confidence and area filtering, followed by cross-class non-maximum suppression. Categories associated with the retained boxes are predicted as present. Fig.~\ref{fig:supp_multilabel} presents the resulting image-level predictions.

\begin{figure*}[p]
    \centering
    \includegraphics[
        width=\textwidth,
        height=0.90\textheight,
        keepaspectratio
    ]{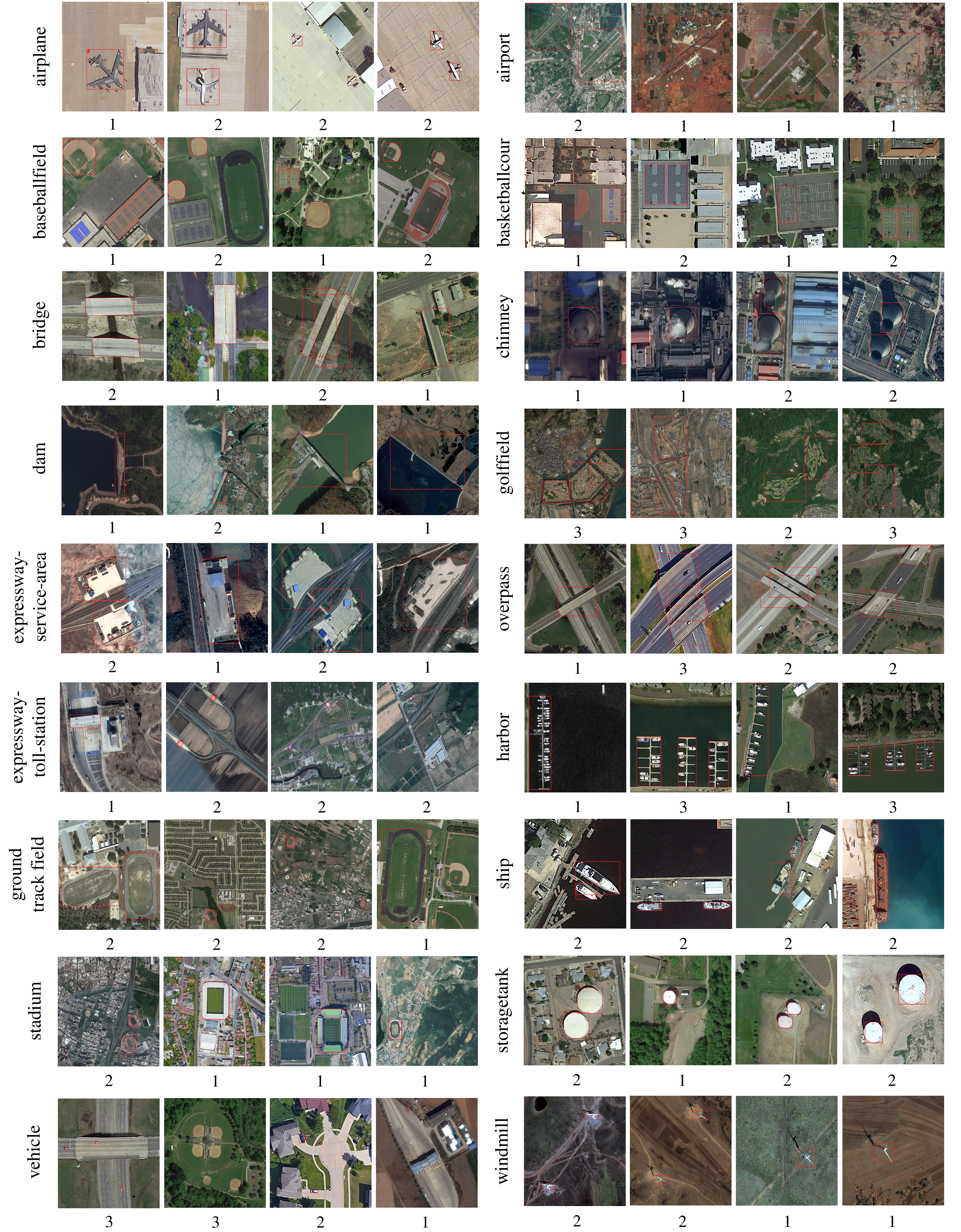}
    \caption{Qualitative results on object counting. Each example shows the target category, counted objects, and predicted count obtained through segmentation-based region extraction or self-template matching.}
    \label{fig:supp_counting}
\end{figure*}

\noindent\textbf{Object Counting.} We derive category-specific counts using dataset-specific postprocessing. For DIOR, candidate boxes are extracted from segmentation predictions using the RemoteSAM mask-to-box pipeline with frozen EPOC boundary refinement, then filtered by confidence and absolute and relative area. For DOTA-v2, a predicted foreground component provides a self-template for rotation-aware template matching, followed by confidence filtering and non-maximum suppression. The count is the number of retained boxes. Fig.~\ref{fig:supp_counting} shows the localized objects and predicted counts.

\end{document}